\documentclass[11pt,a4paper]{article}
\usepackage[T1]{fontenc}
\usepackage[utf8]{inputenc}
\usepackage{lmodern}
\usepackage[margin=1in]{geometry}
\usepackage{microtype}
\usepackage{graphicx}
\usepackage{amsmath,amssymb,amsfonts}
\usepackage{booktabs}
\usepackage{array}
\usepackage{xcolor}
\usepackage{algorithm}
\usepackage{algpseudocode}
\usepackage[title]{appendix}
\usepackage{authblk}
\usepackage[numbers,sort&compress]{natbib}
\usepackage[font=small,labelfont=bf]{caption}
\usepackage[colorlinks=true,linkcolor=blue!45!black,citecolor=blue!45!black,urlcolor=blue!45!black]{hyperref}
\newcommand{\doi}[1]{\url{https://doi.org/#1}}



\newcommand{\tsd}{TSDLoRA}
\newcommand{\tsdv}{TSDLoRA-v1}
\newcommand{\SeedList}{100--104}
\newcommand{\AblSeed}{104}
\newcommand{\ProbeN}{500}
\newcommand{\BaseRank}{8}
\newcommand{\RankMin}{2}
\newcommand{\TrialsV}{60}
\newcommand{\TrialsVone}{150}
\newcommand{\Patience}{3}
\newcommand{\ProbeNGrad}{200}

\newcommand{\AblDecBestRollout}{14}
\newcommand{\AblDecFullBest}{5}
\newcommand{\AblDecFullMinusBest}{$-$0.85}
\newcommand{\AblDecFullMinusMean}{$+$0.28}

\newcommand{\AblEncBestGradient}{12}

\newcommand{\AblEncSpreadMax}{19.42}

\newcommand{\AgreeEG}{$+$0.12}
\newcommand{\AgreeER}{$+$0.02}
\newcommand{\AgreeGR}{$-$0.59}

\newcommand{\CtrlGoraBestBackbones}{6}
\newcommand{\CtrlGoraRatioMax}{2.2}
\newcommand{\CtrlGoraRatioMin}{1.8}

\newcommand{\CtrlPairsAll}{48}

\newcommand{\DecBaseCells}{48}
\newcommand{\DecBaseTuned}{14}
\newcommand{\DecGapAda}{$-$0.76}

\newcommand{\DecGapAdaLlama}{$+$0.11}

\newcommand{\DecGapLoraGemma}{$-$3.26}
\newcommand{\DecGapLoraLlama}{$-$2.03}
\newcommand{\DecGapLoraQwen}{$-$1.41}

\newcommand{\DecPairs}{24}

\newcommand{\DecRankMax}{24}
\newcommand{\DecRankMin}{2}
\newcommand{\DecSdAda}{0.81}
\newcommand{\DecSdLora}{1.07}
\newcommand{\DecSdTsd}{1.12}
\newcommand{\DecShareFirst}{16.8}

\newcommand{\DecShareUniform}{9.1}
\newcommand{\DecTaskRho}{$+$0.78}

\newcommand{\DecVramLoraQwen}{5.04}

\newcommand{\DecVramTsdQwen}{5.08}

\newcommand{\DepthEntropy}{$-$0.02}
\newcommand{\DepthGradient}{$+$0.60}
\newcommand{\DepthRollout}{$-$0.99}
\newcommand{\EncFewerThanLora}{17}
\newcommand{\EncGapAda}{$+$0.17}
\newcommand{\EncGapAdaNoDiv}{$-$0.68}
\newcommand{\EncGapLora}{$-$1.02}

\newcommand{\EncLossLora}{22}
\newcommand{\EncMedianAda}{$-$0.46}

\newcommand{\EncPAda}{= 0.025}
\newcommand{\EncPLora}{< 0.001}
\newcommand{\EncPairs}{24}
\newcommand{\EncParamRatioMax}{125}
\newcommand{\EncParamRatioMin}{37}
\newcommand{\EncSdAda}{1.05}
\newcommand{\EncSdLora}{0.62}
\newcommand{\EncSdTsd}{0.52}

\newcommand{\EncShareLast}{22.4}
\newcommand{\EncShareUniform}{16.7}
\newcommand{\EncUniformAlloc}{7}

\newcommand{\EncWAda}{72}
\newcommand{\EncWLora}{3}

\newcommand{\GapAda}{1.15}
\newcommand{\GapLarge}{0.77}
\newcommand{\GapLora}{1.02}
\newcommand{\GapN}{72}
\newcommand{\GapRho}{$-$0.38}

\newcommand{\GapSmall}{1.34}
\newcommand{\GapTsd}{1.20}
\newcommand{\OracleBase}{4}
\newcommand{\OracleBoost}{12}
\newcommand{\OracleMinP}{0.18}
\newcommand{\OracleRhoEntropy}{$-$0.10}
\newcommand{\OracleRhoGradient}{$-$0.36}
\newcommand{\OracleRhoRollout}{$+$0.39}
\newcommand{\OracleSeeds}{3}
\newcommand{\OracleTasks}{RTE and MRPC}
\newcommand{\SearchGapMax}{6.87}
\newcommand{\SearchGapMean}{2.31}
\newcommand{\SearchGapN}{24}
\newcommand{\TrainCap}{8K}
\newcommand{\AllocBbGemma}{$-$0.08}
\newcommand{\AllocBbLlama}{0.41}
\newcommand{\AllocBbQwen}{0.52}
\newcommand{\AllocBigGap}{7.63}

\newcommand{\AllocEncBigShare}{66}

\newcommand{\AllocEncGap}{1.05}

\newcommand{\AllocEncPairs}{11}
\newcommand{\AllocEncWins}{9}
\newcommand{\AllocGap}{0.53}

\newcommand{\AllocLotoHi}{0.37}
\newcommand{\AllocLotoLo}{0.18}

\newcommand{\AllocNoBigGap}{0.32}

\newcommand{\AllocPairs}{35}
\newcommand{\AllocTaskP}{= 0.109}

\newcommand{\BootB}{20,000}

\newcommand{\FamDecAdaP}{= 0.001}

\newcommand{\FamDecLoraP}{< 0.001}

\newcommand{\FamGoraLoraP}{= 0.135}
\newcommand{\FamGoraTsdP}{< 0.001}
\newcommand{\FamStepAllocP}{= 0.036}
\newcommand{\FamStepMatP}{= 0.031}

\newcommand{\FamTests}{11}
\newcommand{\FloorCells}{3}
\newcommand{\FloorMargin}{10}
\newcommand{\GoraLoraCiHi}{$+$0.06}
\newcommand{\GoraLoraCiLo}{$-$0.93}
\newcommand{\GoraLoraGap}{$-$0.40}
\newcommand{\GoraLoraLosses}{14}

\newcommand{\GoraLoraWins}{10}
\newcommand{\GoraTsdGap}{1.83}

\newcommand{\HolmDecAdaP}{= 0.011}

\newcommand{\HolmDecLoraQwenP}{= 0.055}

\newcommand{\HolmStepAllocP}{= 0.123}
\newcommand{\HolmStepMatP}{= 0.123}

\newcommand{\MatGapAll}{0.69}
\newcommand{\MatGapCurrent}{0.75}
\newcommand{\MatGapReused}{0.53}
\newcommand{\MatWinsAll}{38}

\newcommand{\OracleBenefitAbs}{1.9}
\newcommand{\OracleBenefitSd}{4.9}
\newcommand{\OracleDepthRho}{$-$0.40}
\newcommand{\OracleRhoCrit}{0.58}
\newcommand{\OracleSeedRhoMrpc}{$-$0.17}
\newcommand{\OracleSeedRhoRte}{$-$0.02}
\newcommand{\OracleTaskRho}{$+$0.15}
\newcommand{\RteHoldoutN}{139}
\newcommand{\SameCfgDiffer}{5}
\newcommand{\SameCfgIdentical}{8}
\newcommand{\SameCfgMaxDiff}{1.44}
\newcommand{\SameCfgMedianDiff}{0.17}
\newcommand{\SameCfgPairs}{13}
\newcommand{\StepAllocCiHi}{0.54}
\newcommand{\StepAllocCiLo}{0.04}
\newcommand{\StepAllocGap}{0.28}
\newcommand{\StepAllocGapNoFloor}{0.32}
\newcommand{\StepAllocLosses}{7}

\newcommand{\StepAllocShare}{13}
\newcommand{\StepAllocWins}{17}

\newcommand{\StepMatGap}{0.89}

\newcommand{\StepMatShare}{40}

\newcommand{\StepParamGap}{1.06}

\newcommand{\StepParamShare}{47}

\newcommand{\StepTotalGap}{2.23}

\newcommand{\StepTotalWins}{22}
\def\TabMainEnc{\multicolumn{4}{@{}l}{\emph{RoBERTa-base}} \\
MNLI & \textbf{87.91} & 87.72 & 87.04 \\
QNLI & 92.75 & \textbf{92.91} & 92.59 \\
QQP & \textbf{90.80} & 90.53 & 89.85 \\
RTE & \textbf{77.55} & 73.65 & 74.15 \\
SST-2 & \textbf{94.43} & 94.33 & 93.35 \\
MRPC & \textbf{87.41} & 87.18 & 86.55 \\
CoLA & \textbf{61.28} & 61.26 & 52.72 \\
STS-B & \textbf{90.88} & 90.70 & 90.73 \\
\cmidrule(l){1-4} Mean & \textbf{85.38} & 84.78 & 83.37 \\
\midrule
\multicolumn{4}{@{}l}{\emph{DeBERTa-v3-base}} \\
MNLI & \textbf{90.35} & 89.88 & 90.17 \\
QNLI & 94.33 & \textbf{94.40} & 94.15 \\
QQP & \textbf{92.10} & 89.99 & 91.61 \\
RTE & \textbf{86.06} & 65.42$^\dagger$ & 85.13 \\
SST-2 & \textbf{95.83} & 95.67 & 95.23 \\
MRPC & 88.23 & \textbf{88.85} & 87.99 \\
CoLA & 69.29 & \textbf{69.88} & 69.16 \\
STS-B & 91.56 & \textbf{91.57} & 91.02 \\
\cmidrule(l){1-4} Mean & \textbf{88.47} & 85.71 & 88.06 \\
\midrule
\multicolumn{4}{@{}l}{\emph{ELECTRA-base}} \\
MNLI & 89.11 & 88.83 & \textbf{89.13} \\
QNLI & 92.95 & \textbf{93.37} & 92.96 \\
QQP & \textbf{91.43} & 90.68 & 90.89 \\
RTE & \textbf{82.82} & 82.45 & 81.66 \\
SST-2 & 94.98 & \textbf{95.16} & 94.40 \\
MRPC & 87.47 & \textbf{87.59} & 87.11 \\
CoLA & \textbf{70.80} & 70.10 & 68.72 \\
STS-B & \textbf{91.21} & 90.90 & 90.79 \\
\cmidrule(l){1-4} Mean & \textbf{87.60} & 87.39 & 86.96 \\}
\def\TabMainDec{\multicolumn{4}{@{}l}{\emph{Qwen2.5-1.5B}} \\
PIQA & \textbf{83.77} & 82.84 & 82.64 \\
SIQA & 75.48 & \textbf{75.67} & 75.07 \\
HellaSwag & \textbf{89.02} & 88.44 & 86.97 \\
WinoGrande & \textbf{74.79} & 71.77 & 70.98 \\
BoolQ & \textbf{85.95} & 85.63 & 85.17 \\
ARC-e & 91.48 & \textbf{91.65} & 90.83 \\
ARC-c & \textbf{78.20} & 77.33 & 77.22 \\
OBQA & 83.97 & \textbf{84.41} & 82.48 \\
\cmidrule(l){1-4} Mean & \textbf{82.83} & 82.22 & 81.42 \\
\midrule
\multicolumn{4}{@{}l}{\emph{Llama-3.2-1B}} \\
PIQA & \textbf{77.32} & 76.14 & 75.48 \\
SIQA & \textbf{70.32} & 68.37 & 68.25 \\
HellaSwag & \textbf{83.47} & 81.44 & 79.47 \\
WinoGrande$^{\mathrm{c}}$ & 56.62 & 49.62 & \textbf{56.69} \\
BoolQ & \textbf{82.99} & 82.50 & 82.14 \\
ARC-e & \textbf{75.01} & 74.08 & 73.82 \\
ARC-c & \textbf{50.97} & 48.70 & 48.65 \\
OBQA & \textbf{69.46} & 68.18 & 65.45 \\
\cmidrule(l){1-4} Mean & \textbf{70.77} & 68.63 & 68.74 \\
\midrule
\multicolumn{4}{@{}l}{\emph{Gemma-3-1B}} \\
PIQA & \textbf{76.39} & 76.23 & 73.15 \\
SIQA & \textbf{70.24} & 68.87 & 67.79 \\
HellaSwag & \textbf{81.23} & 80.85 & 76.25 \\
WinoGrande$^{\mathrm{c}}$ & \textbf{56.47} & 51.80 & 52.65 \\
BoolQ & \textbf{83.38} & 82.89 & 81.24 \\
ARC-e & \textbf{74.35} & 71.82 & 70.69 \\
ARC-c$^{\mathrm{c}}$ & 25.73 & 26.30 & \textbf{26.58} \\
OBQA & \textbf{65.81} & 61.44 & 59.16 \\
\cmidrule(l){1-4} Mean & \textbf{66.70} & 65.03 & 63.44 \\}
\def\TabParams{RoBERTa-base & 1.18M & 1.48M & 0.89--1.26M \\
DeBERTa-v3-base & 0.59M & 0.89M & 0.22--0.67M \\
ELECTRA-base & 1.18M & 1.48M & 0.79--1.48M \\
\midrule
Qwen2.5-1.5B & 2.18M & 3.27M & 1.09M \\
Llama-3.2-1B & 1.70M & 2.56M & 0.85M \\
Gemma-3-1B & 1.49M & 2.24M & 0.75M \\}
\def\TabAblEnc{\multicolumn{4}{@{}l}{\emph{RoBERTa-base}} \\
MNLI & 85.45 & \textbf{86.10} & 85.39 \\
QNLI & \textbf{92.38} & 91.65 & 92.20 \\
QQP & 89.93 & \textbf{89.95} & 89.70 \\
RTE & 52.52 & 57.55 & \textbf{71.94} \\
SST-2 & \textbf{93.12} & \textbf{93.12} & 91.97 \\
MRPC & 84.36 & 85.40 & \textbf{86.91} \\
CoLA & 49.16 & 51.78 & \textbf{57.36} \\
STS-B & 89.44 & 89.88 & \textbf{90.01} \\
\midrule
\multicolumn{4}{@{}l}{\emph{DeBERTa-v3-base}} \\
MNLI & 89.65 & \textbf{90.18} & 89.73 \\
QNLI & 93.45 & \textbf{93.74} & 93.19 \\
QQP & \textbf{91.33} & 91.18 & 90.66 \\
RTE & 81.29 & \textbf{86.33} & 79.14 \\
SST-2 & \textbf{96.56} & 96.33 & 96.33 \\
MRPC & 86.91 & 86.21 & \textbf{87.02} \\
CoLA & 62.09 & \textbf{62.39} & 60.25 \\
STS-B & 90.17 & 90.24 & \textbf{90.39} \\
\midrule
\multicolumn{4}{@{}l}{\emph{ELECTRA-base}} \\
MNLI & 87.92 & \textbf{88.12} & 87.92 \\
QNLI & \textbf{92.64} & 92.09 & 91.94 \\
QQP & 89.70 & \textbf{89.89} & 89.18 \\
RTE & 71.94 & \textbf{82.01} & 78.42 \\
SST-2 & 94.04 & 94.04 & \textbf{94.27} \\
MRPC & 86.91 & \textbf{87.02} & 86.79 \\
CoLA & 61.01 & \textbf{63.69} & 62.59 \\
STS-B & 89.87 & 89.78 & \textbf{90.42} \\}
\def\TabAblDec{\multicolumn{5}{@{}l}{\emph{Qwen2.5-1.5B}} \\
PIQA & 82.48 & \textbf{84.26} & 83.15 & 84.15 \\
SIQA & 75.23 & \textbf{75.85} & \textbf{75.85} & 74.51 \\
HellaSwag & 87.10 & 87.20 & \textbf{87.62} & 87.34 \\
WinoGrande & 70.35 & 70.03 & 70.19 & \textbf{70.66} \\
BoolQ & 84.39 & 85.43 & \textbf{86.11} & 85.68 \\
ARC-e & 90.88 & \textbf{91.50} & 91.36 & 90.75 \\
ARC-c & \textbf{78.85} & 75.99 & 77.35 & 78.04 \\
OBQA & 83.37 & 82.57 & \textbf{83.57} & 82.77 \\
\midrule
\multicolumn{5}{@{}l}{\emph{Llama-3.2-1B}} \\
PIQA & 73.50 & 72.62 & \textbf{77.27} & 74.83 \\
SIQA & 69.43 & 69.53 & \textbf{69.84} & 69.02 \\
HellaSwag & \textbf{80.71} & 76.18 & 77.46 & 78.86 \\
WinoGrande & 50.47 & 50.47 & \textbf{59.46} & 59.31 \\
BoolQ & 80.48 & 81.64 & 81.70 & \textbf{81.82} \\
ARC-e & \textbf{73.61} & 73.27 & \textbf{73.61} & 72.86 \\
ARC-c & 46.93 & \textbf{50.89} & \textbf{50.89} & 49.11 \\
OBQA & 64.93 & \textbf{65.53} & 65.33 & 63.13 \\
\midrule
\multicolumn{5}{@{}l}{\emph{Gemma-3-1B}} \\
PIQA & \textbf{73.84} & 71.29 & 73.50 & 73.06 \\
SIQA & 68.50 & 67.15 & 66.01 & \textbf{68.81} \\
HellaSwag & 75.84 & 75.12 & \textbf{76.58} & 75.18 \\
WinoGrande & 51.74 & 52.68 & \textbf{54.10} & 50.63 \\
BoolQ & 82.25 & 81.03 & \textbf{82.37} & 81.33 \\
ARC-e & \textbf{71.97} & 67.62 & 70.07 & 70.41 \\
ARC-c & 22.78 & 24.69 & 25.38 & \textbf{25.92} \\
OBQA & 58.92 & 56.31 & 58.72 & \textbf{60.12} \\}
\def\TabSdEnc{\multicolumn{4}{@{}l}{\emph{RoBERTa-base}} \\
MNLI & 87.91 $\pm$ 0.20 & 87.72 $\pm$ 0.11 & 87.04 $\pm$ 0.12 \\
QNLI & 92.75 $\pm$ 0.16 & 92.91 $\pm$ 0.15 & 92.59 $\pm$ 0.32 \\
QQP & 90.80 $\pm$ 0.06 & 90.53 $\pm$ 0.05 & 89.85 $\pm$ 0.12 \\
RTE & 77.55 $\pm$ 1.97 & 73.65 $\pm$ 1.11 & 74.15 $\pm$ 2.56 \\
SST-2 & 94.43 $\pm$ 0.36 & 94.33 $\pm$ 0.31 & 93.35 $\pm$ 0.44 \\
MRPC & 87.41 $\pm$ 0.42 & 87.18 $\pm$ 0.37 & 86.55 $\pm$ 0.35 \\
CoLA & 61.28 $\pm$ 3.20 & 61.26 $\pm$ 0.64 & 52.72 $\pm$ 1.74 \\
STS-B & 90.88 $\pm$ 0.16 & 90.70 $\pm$ 0.17 & 90.73 $\pm$ 0.43 \\
\midrule
\multicolumn{4}{@{}l}{\emph{DeBERTa-v3-base}} \\
MNLI & 90.35 $\pm$ 0.23 & 89.88 $\pm$ 0.98 & 90.17 $\pm$ 0.14 \\
QNLI & 94.33 $\pm$ 0.16 & 94.40 $\pm$ 0.16 & 94.15 $\pm$ 0.19 \\
QQP & 92.10 $\pm$ 0.51 & 89.99 $\pm$ 0.88 & 91.61 $\pm$ 0.09 \\
RTE & 86.06 $\pm$ 1.04 & 65.42 $\pm$ 14.69 & 85.13 $\pm$ 0.93 \\
SST-2 & 95.83 $\pm$ 0.43 & 95.67 $\pm$ 0.32 & 95.23 $\pm$ 0.06 \\
MRPC & 88.23 $\pm$ 0.55 & 88.85 $\pm$ 0.49 & 87.99 $\pm$ 0.32 \\
CoLA & 69.29 $\pm$ 1.31 & 69.88 $\pm$ 1.56 & 69.16 $\pm$ 0.99 \\
STS-B & 91.56 $\pm$ 0.28 & 91.57 $\pm$ 0.23 & 91.02 $\pm$ 0.31 \\
\midrule
\multicolumn{4}{@{}l}{\emph{ELECTRA-base}} \\
MNLI & 89.11 $\pm$ 0.08 & 88.83 $\pm$ 0.15 & 89.13 $\pm$ 0.18 \\
QNLI & 92.95 $\pm$ 0.18 & 93.37 $\pm$ 0.06 & 92.96 $\pm$ 0.15 \\
QQP & 91.43 $\pm$ 0.09 & 90.68 $\pm$ 0.89 & 90.89 $\pm$ 0.04 \\
RTE & 82.82 $\pm$ 1.07 & 82.45 $\pm$ 0.55 & 81.66 $\pm$ 1.12 \\
SST-2 & 94.98 $\pm$ 0.36 & 95.16 $\pm$ 0.05 & 94.40 $\pm$ 0.21 \\
MRPC & 87.47 $\pm$ 0.48 & 87.59 $\pm$ 0.04 & 87.11 $\pm$ 0.37 \\
CoLA & 70.80 $\pm$ 1.35 & 70.10 $\pm$ 0.90 & 68.72 $\pm$ 1.07 \\
STS-B & 91.21 $\pm$ 0.12 & 90.90 $\pm$ 0.32 & 90.79 $\pm$ 0.22 \\}
\def\TabSdDec{\multicolumn{4}{@{}l}{\emph{Qwen2.5-1.5B}} \\
PIQA & 83.77 $\pm$ 0.84 & 82.84 $\pm$ 0.58 & 82.64 $\pm$ 1.38 \\
SIQA & 75.48 $\pm$ 0.36 & 75.67 $\pm$ 0.90 & 75.07 $\pm$ 0.44 \\
HellaSwag & 89.02 $\pm$ 0.30 & 88.44 $\pm$ 0.28 & 86.97 $\pm$ 0.47 \\
WinoGrande & 74.79 $\pm$ 1.16 & 71.77 $\pm$ 1.67 & 70.98 $\pm$ 1.44 \\
BoolQ & 85.95 $\pm$ 0.27 & 85.63 $\pm$ 0.88 & 85.17 $\pm$ 0.69 \\
ARC-e & 91.48 $\pm$ 0.36 & 91.65 $\pm$ 0.22 & 90.83 $\pm$ 0.30 \\
ARC-c & 78.20 $\pm$ 0.30 & 77.33 $\pm$ 0.69 & 77.22 $\pm$ 1.20 \\
OBQA & 83.97 $\pm$ 0.57 & 84.41 $\pm$ 0.54 & 82.48 $\pm$ 1.29 \\
\midrule
\multicolumn{4}{@{}l}{\emph{Llama-3.2-1B}} \\
PIQA & 77.32 $\pm$ 1.16 & 76.14 $\pm$ 0.33 & 75.48 $\pm$ 0.94 \\
SIQA & 70.32 $\pm$ 1.45 & 68.37 $\pm$ 0.85 & 68.25 $\pm$ 1.05 \\
HellaSwag & 83.47 $\pm$ 0.26 & 81.44 $\pm$ 0.51 & 79.47 $\pm$ 0.44 \\
WinoGrande & 56.62 $\pm$ 3.27 & 49.62 $\pm$ 2.53 & 56.69 $\pm$ 4.20 \\
BoolQ & 82.99 $\pm$ 0.42 & 82.50 $\pm$ 0.88 & 82.14 $\pm$ 0.67 \\
ARC-e & 75.01 $\pm$ 0.98 & 74.08 $\pm$ 1.37 & 73.82 $\pm$ 0.69 \\
ARC-c & 50.97 $\pm$ 1.88 & 48.70 $\pm$ 0.19 & 48.65 $\pm$ 1.36 \\
OBQA & 69.46 $\pm$ 1.94 & 68.18 $\pm$ 0.39 & 65.45 $\pm$ 1.82 \\
\midrule
\multicolumn{4}{@{}l}{\emph{Gemma-3-1B}} \\
PIQA & 76.39 $\pm$ 0.98 & 76.23 $\pm$ 0.82 & 73.15 $\pm$ 1.07 \\
SIQA & 70.24 $\pm$ 0.73 & 68.87 $\pm$ 1.22 & 67.79 $\pm$ 1.63 \\
HellaSwag & 81.23 $\pm$ 0.70 & 80.85 $\pm$ 0.38 & 76.25 $\pm$ 0.70 \\
WinoGrande & 56.47 $\pm$ 3.53 & 51.80 $\pm$ 1.30 & 52.65 $\pm$ 2.14 \\
BoolQ & 83.38 $\pm$ 0.31 & 82.89 $\pm$ 0.29 & 81.24 $\pm$ 0.17 \\
ARC-e & 74.35 $\pm$ 0.69 & 71.82 $\pm$ 0.85 & 70.69 $\pm$ 1.08 \\
ARC-c & 25.73 $\pm$ 1.95 & 26.30 $\pm$ 0.97 & 26.58 $\pm$ 0.69 \\
OBQA & 65.81 $\pm$ 1.22 & 61.44 $\pm$ 0.90 & 59.16 $\pm$ 0.91 \\}
\def\TabData{MNLI & 393K & 4,907 & 4,908 & Acc. \\
QNLI & 105K & 2,732 & 2,731 & Acc. \\
QQP & 364K & 20,216 & 20,214 & Acc. \\
RTE & 2,490 & 138 & 139 & Acc. \\
SST-2 & 67,349 & 436 & 436 & Acc. \\
MRPC & 4,076 & 862 & 863 & Acc. \\
CoLA & 8,551 & 522 & 521 & MCC \\
STS-B & 5,749 & 750 & 750 & Pearson \\
\midrule
PIQA & 8,000 & 900 & 902 & Acc. \\
SIQA & 8,000 & 965 & 965 & Acc. \\
HellaSwag & 8,000 & 5,010 & 5,009 & Acc. \\
WinoGrande & 8,000 & 633 & 634 & Acc. \\
BoolQ & 8,000 & 1,636 & 1,634 & Acc. \\
ARC-e & 2,242 & 1,471 & 1,470 & Acc. \\
ARC-c & 1,113 & 734 & 733 & Acc. \\
OBQA & 4,912 & 498 & 499 & Acc. \\}
\def\TabAgree{RoBERTa-base & $-$0.14 & $+$0.05 & $-$0.88 \\
DeBERTa-v3-base & $+$0.54 & $-$0.42 & $-$0.95 \\
ELECTRA-base & $+$0.20 & $-$0.02 & $-$0.83 \\
\midrule
Qwen2.5-1.5B & $+$0.36 & $+$0.10 & $+$0.19 \\
Llama-3.2-1B & $-$0.21 & $+$0.17 & $-$0.57 \\
Gemma-3-1B & $-$0.01 & $+$0.24 & $-$0.53 \\}
\def\TabCtrl{RoBERTa-base & 80.93 & 82.20 & 82.60 & \textbf{83.49} \\
DeBERTa-v3-base & 86.42 & 86.56 & 87.14 & \textbf{87.53} \\
ELECTRA-base & 85.76 & 85.93 & \textbf{86.39} & \textbf{86.39} \\
\midrule
Qwen2.5-1.5B & 81.42 & 81.94 & 82.46 & \textbf{82.60} \\
Llama-3.2-1B & 68.74 & 69.16 & 69.67 & \textbf{70.00} \\
Gemma-3-1B & 63.44 & 63.36 & 65.01 & \textbf{66.49} \\}
\def\TabCtrlFull{\multicolumn{5}{@{}l}{\emph{RoBERTa-base}} \\
MNLI$^{\ast}$ & 86.03 & 85.94 & 86.87 & \textbf{87.17} \\
QNLI$^{\ast}$ & \textbf{92.76} & 92.46 & 92.69 & 92.71 \\
QQP & 89.92 & 90.17 & 90.62 & \textbf{90.69} \\
RTE & 57.84 & 65.47 & \textbf{72.23} & 70.50 \\
SST-2 & \textbf{93.72} & 93.53 & \textbf{93.72} & 93.49 \\
MRPC & 85.75 & 86.05 & 86.19 & \textbf{87.07} \\
CoLA & 51.85 & 54.24 & 48.42 & \textbf{56.13} \\
STS-B & 89.56 & 89.72 & 90.04 & \textbf{90.14} \\
\midrule
\multicolumn{5}{@{}l}{\emph{DeBERTa-v3-base}} \\
MNLI$^{\ast}$ & 90.10 & 90.10 & \textbf{90.33} & 90.28 \\
QNLI$^{\ast}$ & 93.58 & 93.41 & 93.98 & \textbf{93.99} \\
QQP$^{\ast}$ & 91.15 & 91.29 & 91.70 & \textbf{91.99} \\
RTE$^{\ast}$ & 82.45 & 82.45 & 83.17 & \textbf{83.45} \\
SST-2 & 95.73 & 95.92 & 96.06 & \textbf{96.24} \\
MRPC & 87.02 & 87.21 & \textbf{88.25} & 87.49 \\
CoLA$^{\ast}$ & 61.94 & 61.94 & 63.19 & \textbf{65.70} \\
STS-B & 89.35 & 90.13 & 90.45 & \textbf{91.07} \\
\midrule
\multicolumn{5}{@{}l}{\emph{ELECTRA-base}} \\
MNLI$^{\ast}$ & 88.21 & 88.21 & \textbf{88.57} & 88.37 \\
QNLI & 92.65 & 92.49 & \textbf{93.05} & 92.94 \\
QQP & 89.98 & 90.04 & 90.68 & \textbf{91.56} \\
RTE$^{\ast}$ & 77.70 & 79.14 & \textbf{81.15} & 78.85 \\
SST-2$^{\ast}$ & 95.14 & 95.14 & 95.18 & \textbf{95.37} \\
MRPC$^{\ast}$ & 86.84 & 86.84 & \textbf{87.49} & 87.14 \\
CoLA$^{\ast}$ & 65.71 & 65.71 & 64.45 & \textbf{66.24} \\
STS-B$^{\ast}$ & 89.85 & 89.85 & 90.58 & \textbf{90.66} \\
\midrule
\multicolumn{5}{@{}l}{\emph{Qwen2.5-1.5B}} \\
PIQA & 82.64 & 82.77 & 82.99 & \textbf{84.30} \\
SIQA & 75.07 & \textbf{75.56} & 75.23 & 74.57 \\
HellaSwag & 86.97 & 87.16 & 88.61 & \textbf{89.06} \\
WinoGrande & 70.98 & 73.06 & 73.53 & \textbf{75.90} \\
BoolQ & 85.17 & 85.42 & 85.39 & \textbf{85.68} \\
ARC-e & 90.83 & \textbf{91.61} & \textbf{91.61} & 91.05 \\
ARC-c & 77.22 & 78.06 & \textbf{78.31} & 77.24 \\
OBQA & 82.48 & 81.84 & \textbf{84.01} & 83.01 \\
\midrule
\multicolumn{5}{@{}l}{\emph{Llama-3.2-1B}} \\
PIQA & 75.48 & 75.25 & \textbf{76.23} & 75.94 \\
SIQA & 68.25 & 69.10 & \textbf{70.03} & 69.20 \\
HellaSwag & 79.47 & 79.49 & \textbf{83.90} & 83.73 \\
WinoGrande$^{\mathrm{c}}$ & 56.69 & \textbf{57.73} & 54.45 & 52.08 \\
BoolQ & 82.14 & 82.12 & 83.17 & \textbf{83.66} \\
ARC-e & 73.82 & 74.24 & 74.01 & \textbf{76.04} \\
ARC-c & 48.65 & 49.47 & 47.69 & \textbf{50.01} \\
OBQA & 65.45 & 65.85 & 67.86 & \textbf{69.30} \\
\midrule
\multicolumn{5}{@{}l}{\emph{Gemma-3-1B}} \\
PIQA & 73.15 & 72.93 & \textbf{74.97} & 74.81 \\
SIQA & 67.79 & 68.35 & \textbf{69.58} & 69.24 \\
HellaSwag & 76.25 & 76.48 & \textbf{80.66} & 80.39 \\
WinoGrande$^{\mathrm{c}}$ & 52.65 & 52.49 & 50.06 & \textbf{57.26} \\
BoolQ & 81.24 & 81.82 & 81.92 & \textbf{83.51} \\
ARC-e & 70.69 & 70.73 & 74.24 & \textbf{74.46} \\
ARC-c$^{\mathrm{c}}$ & 26.58 & 25.70 & 25.48 & \textbf{27.50} \\
OBQA & 59.16 & 58.40 & 63.13 & \textbf{64.77} \\}
\def\TabAlloc{Decoders, primary & 24 & 17 & 7 & $+$0.28 & $+$0.24 & $+$0.04 to $+$0.54 & 0.036 \\
\quad Qwen2.5-1.5B & 8 & 7 & 1 & $+$0.52 & $+$0.37 & -- & 0.078 \\
\quad Llama-3.2-1B & 8 & 6 & 2 & $+$0.41 & $+$0.41 & -- & 0.062 \\
\quad Gemma-3-1B & 8 & 4 & 4 & $-$0.08 & $-$0.06 & -- & 0.844 \\
\addlinespace
Encoders with a current search & 11 & 9 & 2 & $+$1.05 & $+$0.19 & $+$0.11 to $+$2.51 & 0.021 \\
\quad RoBERTa-base & 6 & 5 & 1 & $+$1.76 & $+$0.27 & -- & 0.094 \\
\quad DeBERTa-v3-base & 3 & 3 & 0 & $+$0.39 & $+$0.19 & -- & -- \\
\quad ELECTRA-base & 2 & 1 & 1 & $-$0.05 & $-$0.05 & -- & -- \\
\addlinespace
Decoders and these encoders & 35 & 26 & 9 & $+$0.53 & $+$0.23 & $+$0.16 to $+$1.04 & 0.002 \\
\quad without RoBERTa-base RTE & 34 & 25 & 9 & $+$0.32 & $+$0.21 & $+$0.11 to $+$0.55 & 0.004 \\
\midrule
Same configuration & 13 & 2 & 3 & $+$0.08 & $+$0.00 & -- & -- \\}
\def\TabSteps{Uniform-QV over TSDLoRA & 17 of 24 & $+$0.28 & $+$0.04 to $+$0.54 & 13 & 0.036 & 0.123 \\
LoRA-r4 over Uniform-QV & 16 of 24 & $+$0.89 & $+$0.12 to $+$1.68 & 40 & 0.031 & 0.123 \\
LoRA over LoRA-r4 & 19 of 24 & $+$1.06 & $+$0.55 to $+$1.70 & 47 & < 0.001 & < 0.001 \\
\midrule
LoRA over TSDLoRA, total & 22 of 24 & $+$2.23 & $+$1.57 to $+$2.93 & 100 & < 0.001 & < 0.001 \\}
\def\TabFamily{TSDLoRA minus LoRA & 24 & 24 & $-$2.23 & $-$2.93 to $-$1.57 & 6.5 & < 0.001 & < 0.001 \\
\quad on Qwen2.5-1.5B & 8 & 8 & $-$1.41 & $-$2.21 to $-$0.82 & 0 & 0.008 & 0.055 \\
\quad on Llama-3.2-1B & 8 & 8 & $-$2.03 & $-$2.99 to $-$1.12 & 1 & 0.016 & 0.094 \\
\quad on Gemma-3-1B & 8 & 8 & $-$3.26 & $-$4.63 to $-$1.79 & 1 & 0.016 & 0.094 \\
\addlinespace
TSDLoRA minus AdaLoRA & 24 & 24 & $-$0.76 & $-$1.48 to $+$0.13 & 43 & 0.001 & 0.011 \\
\quad on Llama-3.2-1B & 8 & 8 & $+$0.11 & $-$1.41 to $+$2.29 & 8 & 0.195 & 0.271 \\
\addlinespace
Uniform-QV minus TSDLoRA & 24 & 24 & $+$0.28 & $+$0.04 to $+$0.54 & 77 & 0.036 & 0.123 \\
LoRA-r4 minus Uniform-QV & 24 & 23 & $+$0.89 & $+$0.12 to $+$1.68 & 67.5 & 0.031 & 0.123 \\
LoRA minus LoRA-r4 & 24 & 24 & $+$1.06 & $+$0.55 to $+$1.70 & 22.5 & < 0.001 & < 0.001 \\
GoRA minus TSDLoRA & 24 & 24 & $+$1.83 & $+$0.95 to $+$2.65 & 25.5 & < 0.001 & < 0.001 \\
GoRA minus LoRA & 24 & 24 & $-$0.40 & $-$0.93 to $+$0.06 & 97 & 0.135 & 0.271 \\}

\title{LoRA Rank Allocation from a Searched Mixture of Three Layer Signals Gives No Gain over Uniform Rank: A Controlled Study}
\author[1]{Hironmoy Roy Rudra\thanks{Equal contribution.}}
\author[1]{Priyankan Biswas\protect\footnotemark[1]}
\author[1]{Zamiul Rashid\protect\footnotemark[1]}
\author[1]{Sabbir Hossain Prince}
\author[1]{Md Musfikur Rahman Sifar}
\author[1]{Farig Sadeque}
\affil[1]{Department of Computer Science and Engineering, BRAC University, Dhaka, Bangladesh}
\affil[ ]{\small\texttt{\{hironmoy.roy.rudra, priyankan.biswas, zamiul.rashid, sabbir.hossain.prince, musfikur.rahman.sifar\}@g.bracu.ac.bd}}
\affil[ ]{\small\texttt{farig.sadeque@bracu.ac.bd}}
\date{}
\hypersetup{pdftitle={LoRA Rank Allocation from a Searched Mixture of Three Layer Signals Gives No Gain over Uniform Rank: A Controlled Study}, pdfauthor={Hironmoy Roy Rudra, Priyankan Biswas, Zamiul Rashid, Sabbir Hossain Prince, Md Musfikur Rahman Sifar, Farig Sadeque}}

\begin{document}
\maketitle

\begin{abstract}
Low-rank adaptation (LoRA) gives every adapted layer the same rank. Several methods instead distribute a rank budget by an estimate of layer importance. We introduce and test one such design, task-specific dynamic LoRA (\tsd{}). It scores each layer before fine-tuning by attention entropy, a gradient norm and a rollout increment. Searched weights mix the three signals, and rank goes to the query and value projections. The primary evaluation uses eight commonsense tasks, three decoders of 1--1.5B parameters, five seeds and a holdout split unseen by the search. \tsd{} trains half the adapter parameters of LoRA. It is less accurate on \StepTotalWins{} of \DecPairs{} pairs, by \StepTotalGap{} points on average. Control arms split this difference into three steps. Uniform rank on the same projections is \StepAllocGap{} points above the searched allocation ($p \FamStepAllocP$, not significant after correction). LoRA at rank 4 on all four attention projections has the same parameter count and adds \StepMatGap{} points. The LoRA baseline at rank 8, with twice the parameters and its own training settings, adds \StepParamGap{}. On \AllocEncPairs{} encoder pairs the allocation is \AllocEncGap{} points below uniform rank, and one pair supplies \AllocEncBigShare{} percent of that. The gradient and rollout signals order the layers by depth in opposite directions, the rollout signal largely by construction. In this study the searched allocation therefore gives no gain over uniform rank. The experiments do not separate rank from the update scale that changes with it, and they do not identify the cause.
\end{abstract}

\noindent\textbf{Keywords:} Parameter-efficient fine-tuning, Low-rank adaptation, Layer importance, Rank allocation, Transformers, Negative results

\section{Introduction}\label{sec:intro}

Low-rank adaptation (LoRA)~\cite{hu2022lora} freezes a pretrained model and learns a low-rank update $BA$ for selected weight matrices. It assigns the same rank to every adapted layer. Yet probing studies find that layers carry different linguistic functions~\cite{tenney2019bert,rogers2020primer}, and fine-tuning changes the upper layers most~\cite{merchant2020bert}. A line of work therefore allocates rank nonuniformly. AdaLoRA prunes singular values during training~\cite{zhang2023adalora}, SoRA learns sparsity gates~\cite{ding2023sora}, ALoRA reallocates rank by ablation~\cite{liu2024alora} and GoRA assigns budgets from gradient statistics before training~\cite{he2025gora}.

A pre-training allocation is attractive because it costs one pass over a small sample instead of a training-time schedule. Whether it helps depends on whether its signals measure what extra rank buys. We study that question with task-specific dynamic LoRA (\tsd{}), a design introduced in this study. It computes three per-layer signals on the frozen model, namely attention entropy, a gradient norm and an attention rollout increment. We call that pass the probe. It is a set of statistics and not a trained probing classifier. \tsd{} combines the signals into one composite score and shares a fixed rank budget in proportion to it (Fig.~\ref{fig:method}). A hyperparameter search chooses how the three signals are weighted for each task. The study tests the outcome of the allocation directly. It tests the validity of each signal only weakly.

The decoder experiments use the probe of Section~\ref{sec:signals} and report scores on a split that the search never sees. They are the primary evidence. The encoder experiments began with a first version of the method, which we call \tsdv{}. Its rollout term reduces to a fixed preference for the first layer. The search of that version also chose the rank budget and the adapted matrices, and it selected on the reported split. Appendix~\ref{app:vone} reports its results. The controls of Section~\ref{sec:controls} use the current protocol on all six backbones, and the encoder pairs enter them as a secondary analysis.

\begin{itemize}
\item \textbf{Evaluation:} Five-seed results for \tsd{}, LoRA and AdaLoRA on eight commonsense reasoning tasks with three decoders, scored on a split that the search never sees. Encoder results on eight GLUE tasks are secondary.
\item \textbf{Decomposition:} On the decoders \tsd{} halves the adapter parameters of LoRA and is \StepTotalGap{} points less accurate. Control arms split that difference into an allocation step, a matrices step at equal parameter count and a step that doubles the parameters.
\item \textbf{Allocation Result:} Uniform rank is \StepAllocGap{} points above the searched allocation on the decoders, which is not significant after correction for \FamTests{} tests. The allocation gives no gain in either architecture family.
\item \textbf{Signal Analysis:} The gradient and rollout signals order the layers by depth in opposite directions, and the selected allocations reflect the backbone more than the task. A same-seed ablation and a per-layer oracle are too noisy to rank the signals.
\end{itemize}

Three findings do not depend on the tested design. At equal parameter count, rank 4 on four attention projections is more accurate than rank 8 on two in \MatWinsAll{} of \CtrlPairsAll{} pairs. Scores selected and reported on one split overstate a result by an amount comparable to the differences between methods. Two runs of one configuration differ by up to \SameCfgMaxDiff{} points. A difference of a few tenths of a point in one cell therefore carries no information.

\section{Related Work}\label{sec:related}

\textbf{Parameter Efficient Fine Tuning:} Adapters insert small bottleneck modules~\cite{houlsby2019adapters}, prompt and prefix tuning learn continuous input vectors~\cite{lester2021prompt,li2021prefix} and BitFit trains only biases~\cite{benzaken2022bitfit}. LoRA adds a low-rank update that merges into the frozen weight at inference~\cite{hu2022lora}, and we use its HuggingFace implementation~\cite{mangrulkar2022peft} for the baselines. DoRA decomposes the pretrained weight into magnitude and direction and applies the low-rank update to the direction~\cite{liu2024dora}. It keeps a uniform rank. The standard factor $\alpha / r$ ties the scale of the update to its rank. Rank-stabilized LoRA replaces it with $\alpha / \sqrt{r}$, on the argument that the standard factor slows learning at higher rank~\cite{kalajdzievski2023rslora}.

\textbf{Nonuniform Rank:} AdaLoRA parameterizes each update in SVD form and prunes the least important singular values during training~\cite{zhang2023adalora}. SoRA gates rank components with a sparsity penalty~\cite{ding2023sora}, and DyLoRA trains a range of ranks at once~\cite{valipour2023dylora}. ALoRA moves rank between modules by measuring the loss of removing it~\cite{liu2024alora}. IncreLoRA adds rank to the modules that need it during training~\cite{zhang2023increlora}, and AutoLoRA learns a selection variable for every rank component by meta learning~\cite{zhang2024autolora}. Among the methods compared here, GoRA is the closest to our setting. It estimates importance from gradients on a calibration set, fixes the per-layer budget before training and initializes the adapters from the same gradients~\cite{he2025gora}. \tsd{} replaces the single gradient signal with a searched mixture of three signals. Section~\ref{sec:controls} compares the two, although GoRA also changes the initialization and the scale. Uniform allocation has support of its own. A study of design spaces for parameter-efficient fine-tuning found that spreading the trainable parameters uniformly over layers was the better pattern~\cite{chen2023designspaces}. Work on pruning at initialization found that shuffling the weights that a saliency score selects within each layer preserved accuracy~\cite{frankle2021pruning}. That finding is the closest precedent for doubting a score computed once before training.

\textbf{Layer and Head Importance:} Attention entropy~\cite{zhai2023entropy} and attention rollout~\cite{abnar2020rollout} were introduced as diagnostics of training stability and of attribution. The gradient norm of a layer's parameters is closer to the gradient-based head importance of \citet{michel2019sixteen} than to the attribution of a prediction to its inputs~\cite{ancona2018gradient}. Head pruning shows that many attention heads can be removed with little loss~\cite{michel2019sixteen,voita2019heads}. The debate on attention as explanation warns that attention weights need not reflect what a layer contributes~\cite{jain2019attention,wiegreffe2019attention}. A related line selects whole layers rather than ranks. LISA samples the layers it updates during training~\cite{pan2024lisa}. Surgical fine-tuning shows that tuning a well-chosen subset of layers can beat full fine-tuning under distribution shift~\cite{lee2023surgical}. That warning motivates checking the signals against an intervention. The oracle of Section~\ref{sec:oracle} is a first attempt, and it is inconclusive. Attribution research also validates a score against a randomized model~\cite{adebayo2018sanity}, a check that this study did not run.

\section{Method}\label{sec:method}

\begin{figure}[!htbp]
  \centering
  \includegraphics[width=\linewidth]{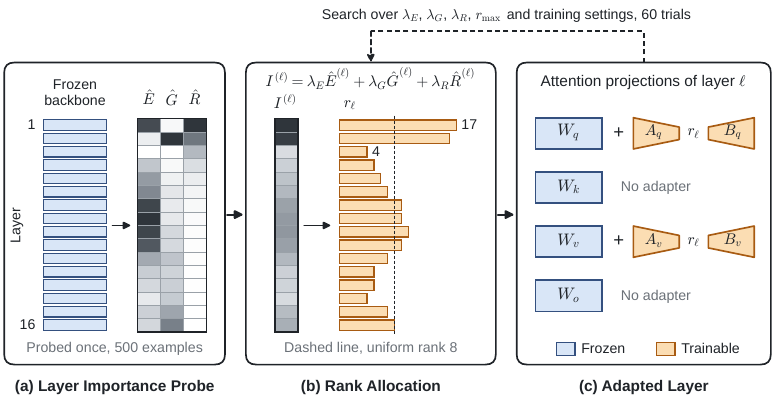}
  \caption{The \tsd{} method, drawn with the values of one probe and search, Llama-3.2-1B on ARC-e. (a) The frozen backbone is probed once on \ProbeN{} training examples. The grid holds the normalized attention entropy $\hat{E}$, gradient norm $\hat{G}$ and rollout increment $\hat{R}$ of every layer. Darker cells are higher. (b) The composite score $I^{(\ell)}$ mixes the three signals with searched weights, and each layer receives rank in proportion to it. The bars are the allocated ranks $r_\ell$, and the dashed line marks uniform rank \BaseRank{}. (c) Adapters $A$ and $B$ of rank $r_\ell$ are added to the query and value projections. The key and output projections stay frozen. The dashed arrow is the search, which proposes the weights, the rank ceiling $r_{\max}$ and the training settings in each of \TrialsV{} trials.}
  \label{fig:method}
\end{figure}

\subsection{Problem Formulation}

Consider a transformer with $L$ layers. For an input of $T$ tokens, layer $\ell$ produces attention weights $\mathcal{A}^{(\ell)} \in \mathbb{R}^{H \times T \times T}$ over $H$ heads, and every attention row is a probability distribution,
\begin{equation}
\sum_{j=1}^{T} \mathcal{A}^{(\ell)}_{h,i,j} = 1 \quad \text{for all } h, i, \ell .
\label{eq:rowstoch}
\end{equation}
LoRA adapts a frozen projection $W^{(\ell)} \in \mathbb{R}^{d \times d}$ of layer $\ell$ with an update of rank $r_\ell$,
\begin{equation}
W^{(\ell)}_{\mathrm{adapted}} = W^{(\ell)} + \frac{\alpha}{r_\ell}\, B^{(\ell)} A^{(\ell)} ,
\label{eq:lora}
\end{equation}
where $A^{(\ell)} \in \mathbb{R}^{r_\ell \times d}$, $B^{(\ell)} \in \mathbb{R}^{d \times r_\ell}$ starts at zero and $\alpha$ is a scaling constant. The equations are written for a square projection. The key and value projections of the decoders are rectangular under grouped-query attention, which changes nothing below. Uniform LoRA gives every layer the same rank. Rank allocation instead chooses the ranks under a global budget,
\begin{equation}
\sum_{\ell=1}^{L} r_\ell = R_{\mathrm{tot}}, \qquad r_{\min} \le r_\ell \le r_{\max} .
\label{eq:budget}
\end{equation}
\tsd{} fixes the budget at $R_{\mathrm{tot}} = \BaseRank L$, the capacity of uniform rank \BaseRank{}, sets $r_{\min} = \RankMin$ and adapts the query and value projections of every layer. It chooses the ranks from three per-layer signals, shown in panels (a) and (b) of Fig.~\ref{fig:method}. The signals are computed once for each task and backbone on \ProbeN{} training examples passed through the frozen model. Every trial of the search reuses them. With budget and matrices fixed, any difference from uniform rank at equal budget comes from the rank vector. That vector acts twice. It sets the capacity of each layer, and through Eq.~\eqref{eq:lora} it sets the scale $\alpha / r_\ell$ of the update.

\subsection{Probe Signals}\label{sec:signals}

Each signal is a candidate measure of how much a layer matters for the task. Each rests on an assumption, which is stated with it and examined in Section~\ref{sec:analysis}.

\textbf{Attention Entropy:} The entropy of layer $\ell$ averages the row entropies over heads and query positions,
\begin{equation}
E^{(\ell)} = \frac{1}{HT} \sum_{h=1}^{H} \sum_{i=1}^{T} \Big( -\sum_{j=1}^{T} \mathcal{A}^{(\ell)}_{h,i,j} \log \mathcal{A}^{(\ell)}_{h,i,j} \Big).
\label{eq:entropy}
\end{equation}
Under a causal mask row $i$ has only $i$ valid entries. For decoders each row entropy is therefore divided by $\log i$, and the first position and padding are excluded. The signal enters the composite without inversion, so layers with diffuse attention receive more rank. The assumption is that a layer which integrates context broadly needs more capacity to adapt than a layer with focused attention.

\textbf{Gradient Norm:} After one backward pass of the task loss through the untrained classification head,
\begin{equation}
G^{(\ell)} = \frac{1}{\sqrt{n_\ell}} \sum_{\theta \in \Theta_\ell} \big\lVert \nabla_\theta \mathcal{L} \big\rVert_2 ,
\label{eq:gradient}
\end{equation}
where $\Theta_\ell$ are the parameter tensors of layer $\ell$, including its feed-forward block, and $n_\ell$ is their total number of entries. The norm is taken of the batch gradient and averaged over the batches of \ProbeNGrad{} probe examples. Dividing by $\sqrt{n_\ell}$ keeps layers of different width comparable. The assumption is that layers on which the task loss pulls hardest gain most from adaptation. The signal covers the whole layer, although rank goes to two projections. It is not the weight-times-gradient sensitivity of pruning methods and of AdaLoRA~\cite{zhang2023adalora}.

\textbf{Rollout Increment:} Following \citet{abnar2020rollout}, the head-averaged map $\bar{\mathcal{A}}^{(\ell)}$ is mixed with the residual path as $\tilde{\mathcal{A}}^{(\ell)} = \tfrac{1}{2}\bar{\mathcal{A}}^{(\ell)} + \tfrac{1}{2} I$ with rows renormalized. The mixed map is accumulated as $M^{(\ell)} = \tilde{\mathcal{A}}^{(\ell)} M^{(\ell-1)}$ from $M^{(0)} = I$. The signal of layer $\ell$ is how much the layer changes the accumulated map,
\begin{equation}
R^{(\ell)} = \frac{1}{T} \big\lVert M^{(\ell)} - M^{(\ell-1)} \big\rVert_F ,
\label{eq:rollout}
\end{equation}
with $T$ the unpadded length of each example. We call $R^{(\ell)}$ the rollout increment. It is derived from attention rollout and is not the rollout map itself, which attributes outputs to input tokens. The assumption is that the layers which change the accumulated attention flow most matter most. Apart from the renormalization the increment equals $\tfrac{1}{2}(\bar{\mathcal{A}}^{(\ell)} - I) M^{(\ell-1)}$. Products of row-stochastic matrices contract the differences between their rows, so the increment tends to shrink with depth for any attention pattern. The signal therefore acts largely as a preference for early layers, which Section~\ref{sec:analysis} confirms. Entropy and the rollout increment are averaged over the \ProbeN{} probe examples.

\textbf{First Version:} The encoder results in Appendix~\ref{app:vone} come from \tsdv{}, whose probe differs in two terms. Its gradient signal omits the factor $1/\sqrt{n_\ell}$, and its attention rollout proxy is the running product of the mean attention weight of each layer, $\bar{R}^{(\ell)} = \prod_{k \le \ell} \operatorname{mean}(\bar{\mathcal{A}}^{(k)})$. Because every row of $\bar{\mathcal{A}}^{(k)}$ sums to one,
\begin{equation}
\operatorname{mean}\big(\bar{\mathcal{A}}^{(k)}\big) = \frac{1}{T^2} \sum_{i,j} \bar{\mathcal{A}}^{(k)}_{i,j} = \frac{1}{T},
\label{eq:proxy}
\end{equation}
which gives $\bar{R}^{(\ell)} = T^{-\ell}$ for every model and task. After min--max normalization the proxy equals one at the first layer and is nearly zero elsewhere. We keep its name for traceability, but it acts as a fixed preference for the first layer rather than as a measurement of attention flow. The version described above replaces it. The search of \tsdv{} also differed. It chose the rank budget, the rank bounds and the adapted matrices among the four attention projections. It selected on the full development set (Appendix~\ref{app:protocol}).

\subsection{Composite Score and Allocation}

Each signal $X \in \{E, G, R\}$ is min--max normalized across layers to $\hat{X}^{(\ell)}$, and a flat signal is set to $1/L$. The normalization stretches every signal to the full range, whatever its raw spread across layers. The composite score is
\begin{equation}
I^{(\ell)} = \lambda_E \hat{E}^{(\ell)} + \lambda_G \hat{G}^{(\ell)} + \lambda_R \hat{R}^{(\ell)} ,
\label{eq:composite}
\end{equation}
with non-negative weights that sum to one. Algorithm~\ref{alg:alloc} first gives each layer its proportional share of the budget,
\begin{equation}
\tilde{r}_\ell = R_{\mathrm{tot}}\, \frac{I^{(\ell)}}{\sum_{k=1}^{L} I^{(k)}} ,
\label{eq:share}
\end{equation}
and then rounds the share down and clips it to the bounds,
\begin{equation}
r^{(0)}_\ell = \min\big(r_{\max}, \max(r_{\min}, \lfloor \tilde{r}_\ell \rfloor)\big) .
\label{eq:quant}
\end{equation}
The residual $\Delta R = R_{\mathrm{tot}} - \sum_\ell r^{(0)}_\ell$ is repaired one rank at a time. Layers are visited in order of their fractional remainder $\tilde{r}_\ell - r^{(0)}_\ell$ and moved by one rank within their bounds until Eq.~\eqref{eq:budget} holds. When $L\, r_{\min}$ or $L\, r_{\max}$ equals the budget, every layer is forced to the same rank and the allocation is uniform.

\begin{algorithm}[!htbp]
\caption{Rank allocation under a global budget}
\label{alg:alloc}
\begin{algorithmic}[1]
\Require Scores $I^{(1..L)}$, budget $R_{\mathrm{tot}}$, bounds $r_{\min}, r_{\max}$
\Ensure Ranks $r_{1..L}$ with $\sum_\ell r_\ell = R_{\mathrm{tot}}$
\For{$\ell = 1$ \textbf{to} $L$}
  \State $\tilde{r}_\ell \gets R_{\mathrm{tot}}\, I^{(\ell)} / \sum_k I^{(k)}$
  \State $r_\ell \gets \min(r_{\max}, \max(r_{\min}, \lfloor \tilde{r}_\ell \rfloor))$
\EndFor
\While{$\sum_\ell r_\ell \ne R_{\mathrm{tot}}$ \textbf{and} fewer than $2L$ sweeps}
  \For{$\ell$ in decreasing order of $\tilde{r}_\ell - r_\ell$}
    \State Change $r_\ell$ by one so that $\sum_\ell r_\ell$ moves toward $R_{\mathrm{tot}}$, if $r_\ell$ stays in $[r_{\min}, r_{\max}]$
  \EndFor
\EndWhile
\State \Return $r_{1..L}$
\end{algorithmic}
\end{algorithm}

\subsection{Search}

For each task and backbone a tree-structured Parzen estimator~\cite{bergstra2011tpe} in Optuna~\cite{akiba2019optuna} runs \TrialsV{} trials with median pruning (dashed arrow in Fig.~\ref{fig:method}). Trial $t$ samples
\begin{equation}
\theta^{(t)} = \{\eta, b, n_{\mathrm{ep}}, \omega, \alpha, p, r_{\max}, \lambda_E, \lambda_G, \lambda_R\} ,
\label{eq:theta}
\end{equation}
namely the learning rate, batch size, number of epochs, weight decay, LoRA scaling, dropout and rank ceiling $r_{\max} \in \{12, 16, 24\}$. Each signal weight is drawn from $[0.05, 1]$, and the three weights are then normalized to sum to one. The objective is the task metric on the selection half of the development set,
\begin{equation}
\mathcal{J}\big(\theta^{(t)}\big) = \mathbb{E}_{(x,y) \sim D_{\mathrm{select}}} \Big[ \mathcal{M}\big(f_{\theta^{(t)}}(x), y\big) \Big] ,
\label{eq:objective}
\end{equation}
where $\mathcal{M}$ is accuracy, the Matthews correlation or the Pearson correlation. The holdout half never enters the search, and Appendix~\ref{app:protocol} lists the ranges.

\section{Experimental Setup}\label{sec:setup}

\textbf{Backbones and Tasks:} The encoders are RoBERTa-base~\cite{liu2019roberta}, DeBERTa-v3-base~\cite{he2023debertav3} and ELECTRA-base~\cite{clark2020electra}, evaluated on eight GLUE tasks~\cite{wang2019glue}. The decoders are Qwen2.5-1.5B~\cite{yang2024qwen25}, Llama-3.2-1B~\cite{grattafiori2024llama3} and Gemma-3-1B~\cite{gemma2025gemma3}, with 28, 16 and 26 layers. They are evaluated on eight commonsense reasoning tasks in the grouping of \citet{hu2023llmadapters}, namely PIQA~\cite{bisk2020piqa}, SIQA~\cite{sap2019siqa}, HellaSwag~\cite{zellers2019hellaswag}, WinoGrande~\cite{sakaguchi2020winogrande}, BoolQ~\cite{clark2019boolq}, ARC-e and ARC-c~\cite{clark2018arc} and OBQA~\cite{mihaylov2018obqa}. Each decoder task is a multiple-choice classification over lettered answers. The classifier reads the hidden state of the last token. It is initialized from the language-model output rows of the answer letters, identically for every method.

\begin{table}[!htbp]
\caption{Tasks and split sizes. Select and Holdout are the two halves of each development set, split once with a fixed seed. The decoder results and the ablation use them as described in Section~\ref{sec:setup}. The results of \tsdv{} use the whole development set. Training sizes above 100K are rounded to thousands. Acc. is accuracy and MCC the Matthews correlation.}
\label{tab:data}
\centering
\footnotesize
\begin{tabular*}{\textwidth}{@{\extracolsep{\fill}}lrrrl@{}}
\toprule
Task & Train & Select & Holdout & Metric \\
\midrule
\TabData
\bottomrule
\end{tabular*}
\end{table}

\textbf{Data:} Table~\ref{tab:data} lists the tasks and split sizes. MRPC uses the Microsoft Research paraphrase training and test files, and its test file is used as the development set. Each Commonsense-8 training set is a label-stratified subsample of at most \TrainCap{} examples. Any example whose question stem also occurs in the development set is removed. Every decoder input lists the question and its lettered options and ends with the word \emph{Answer}.

\textbf{Reporting Protocol:} The development set of every decoder task is split once, with a fixed seed, into a selection half and a holdout half. Both the search and early stopping (patience \Patience) use the selection half. The reported number is the holdout score at the epoch chosen on the selection half, averaged over seeds \SeedList. The results of \tsdv{} follow the first protocol. In it, roughly \TrialsVone{} trials per pair were scored on the full development set that also produced the reported number.

\textbf{Baselines:} LoRA uses uniform rank 8, and AdaLoRA prunes from rank 12 to a target of 8. Both run through the \texttt{peft} library on all four attention projections. AdaLoRA is thereby restricted to the attention projections, while its published form also allocates over the feed-forward weights. On the decoders each baseline has two configurations. The default configuration is fixed for all tasks. The shared configuration reuses the training settings that the \tsd{} search selected for the task. Each baseline cell reports the configuration with the higher mean accuracy on the selection half. The shared one is chosen in \DecBaseTuned{} of \DecBaseCells{} cells. Neither baseline has a search of its own. Appendix~\ref{app:protocol} lists the settings.

\textbf{Control Arms:} Three further arms run under the decoder protocol on all six backbones, with seeds \SeedList{} and the holdout score reported. Uniform-QV gives every layer rank \BaseRank{} on the query and value projections, the budget and matrices of \tsd{}. LoRA-r4 adapts all four attention projections at rank 4, which matches the adapter parameters of \tsd{} exactly. Both reuse the searched training settings of \tsd{} for each task. Uniform-QV therefore differs from \tsd{} in the rank vector alone, which includes the per-layer scale $\alpha / r_\ell$ of Eq.~\eqref{eq:lora}. No arm holds that scale fixed. LoRA-r4 differs from Uniform-QV in the set of matrices and in the scale, which is $\alpha / 4$ against $\alpha / 8$.

GoRA~\cite{he2025gora} allocates rank from gradients before training, initializes the adapters from the same gradients and uses the scale $\alpha / \sqrt{r}$. We reimplemented it on the \texttt{peft} library after the released code. It adapts all four projections at about the parameter count of LoRA, which is \CtrlGoraRatioMin{} to \CtrlGoraRatioMax{} times that of \tsd{}. It runs with the default LoRA configuration and has no search of its own.

On the encoders these arms are compared with a retraining of \tsd{} under the current protocol, not with \tsdv{}. All 24 encoder pairs were searched in the first version. The run records of that version were lost before the retraining and could not be restored. A searched allocation under the current probe is available for \AllocEncPairs{} pairs. For the other \SameCfgPairs{} the retraining reuses the training settings that the first search selected and gives every layer rank \BaseRank{}. In these pairs \tsd{} and Uniform-QV are one configuration, so they do not test the allocation. Their differences measure the variation between two runs of one configuration. The \AllocEncPairs{} pairs are a secondary analysis. Which pairs they are follows from which search records exist.

\textbf{Statistics:} The primary design is the set of \DecPairs{} decoder pairs, the only complete design under the current protocol. One pair is one task on one backbone. Methods are compared by a two-sided Wilcoxon signed-rank test~\cite{wilcoxon1945} over paired five-seed means, following \citet{dror2018hitchhiker}. The $p$ values come from the exact distribution of the statistic, with zero differences dropped and midranks for ties. The confirmatory family has \FamTests{} tests on these pairs (Appendix~\ref{app:family}). Six compare \tsd{} with LoRA and AdaLoRA, pooled and for single decoders. Five belong to the control arms. Holm's correction~\cite{holm1979} is applied over the family, and the text gives raw and corrected values. Every other test is exploratory.

Intervals are 95\% percentile bootstrap intervals over pairs, with \BootB{} resamples. All tests use the five-seed means as printed in the tables, so a reader can recompute them. Pairs on one backbone share a model and pairs on one task share data, so the pairs are not fully independent. The pairs are the units of every test. The results therefore describe these pairs and not a population of backbones.

\section{Results}\label{sec:results}

\begin{table}[!htbp]
\caption{Decoder scores of \tsd{}, LoRA and AdaLoRA on the holdout half of each development set. Each value is the mean accuracy over five seeds, multiplied by 100. Each baseline is the better of its default and shared configurations by selection-half accuracy. Bold marks the best mean in a row, and each Mean row averages the eight tasks above it. The letter c marks pairs in which no arm of this table or of Table~\ref{tab:ctrl-full} exceeds chance by \FloorMargin{} points. Standard deviations are in Appendix~\ref{app:sd}.}
\label{tab:main}
\centering
\footnotesize
\begin{tabular*}{\textwidth}{@{\extracolsep{\fill}}lrrr@{}}
\toprule
Task & LoRA & AdaLoRA & \tsd{} \\
\midrule
\TabMainDec
\bottomrule
\end{tabular*}
\end{table}

\textbf{Accuracy:} \tsd{} is less accurate than LoRA on the decoders (Table~\ref{tab:main}). It trails LoRA in \StepTotalWins{} of \DecPairs{} pairs, by \StepTotalGap{} points on average ($p \FamDecLoraP$, also after Holm's correction). Its mean difference from LoRA is \DecGapLoraQwen{} points on Qwen2.5-1.5B, \DecGapLoraLlama{} on Llama-3.2-1B and \DecGapLoraGemma{} on Gemma-3-1B. None of the three single-decoder tests stays below 0.05 after correction, and the smallest corrected value is $p \HolmDecLoraQwenP$. Eight tasks give a single-backbone test little power. The mean difference from AdaLoRA is \DecGapAda{} points ($p \FamDecAdaP$, corrected $p \HolmDecAdaP$), with Llama-3.2-1B the exception at \DecGapAdaLlama{} points. Appendix~\ref{app:family} lists every test of the family with its statistic and interval. The first version shows the same direction on the encoders (Appendix~\ref{app:vone}). Its scores were selected on the reported split and are outside the family.

\textbf{Seed Variability:} \tsd{} is not more stable than the baselines. Its standard deviation over seeds, averaged over the decoder tasks, is \DecSdTsd{} points, against \DecSdLora{} for LoRA and \DecSdAda{} for AdaLoRA. The decoder difference from LoRA is therefore about twice the seed variation of either method.

\begin{table}[!htbp]
\caption{Trainable adapter parameters per backbone. AdaLoRA is counted at its initial rank. The encoder values are those of \tsdv{}, which include the classification head for RoBERTa and ELECTRA but not for DeBERTa-v3. The \tsdv{} range spans the searched budgets of the eight tasks. The decoder values exclude the classification head, which adds at most 10K parameters, and \tsd{} has one fixed budget per decoder.}
\label{tab:params}
\centering
\footnotesize
\begin{tabular*}{\textwidth}{@{\extracolsep{\fill}}lrrr@{}}
\toprule
Backbone & LoRA & AdaLoRA & \tsd{} \\
\midrule
\TabParams
\bottomrule
\end{tabular*}
\end{table}

\textbf{Parameters and Memory:} On every decoder \tsd{} trains exactly half the adapter parameters of LoRA and one third of AdaLoRA at its initial rank (Table~\ref{tab:params}). The saving follows from adapting two projections instead of four, because the budget equals uniform rank \BaseRank{} on those two projections. Peak training memory is almost unchanged, at \DecVramTsdQwen{}\,GB for \tsd{} against \DecVramLoraQwen{}\,GB for LoRA on Qwen2.5-1.5B, because the frozen weights and activations dominate it. On the encoders \tsdv{} also searched the budget and the adapted matrices. It used fewer parameters than LoRA in \EncFewerThanLora{} of \EncPairs{} pairs, between \EncParamRatioMin{} and \EncParamRatioMax{} percent of the LoRA count.

\begin{table}[!htbp]
\caption{Controls under the current protocol. Each value is the mean over the eight tasks of a backbone of the five-seed holdout score, multiplied by 100. Uniform-QV and LoRA-r4 train the same adapter parameters as \tsd{} with its searched training settings, and LoRA-r4 runs at twice the update scale. GoRA trains \CtrlGoraRatioMin{} to \CtrlGoraRatioMax{} times as many with the default LoRA settings. Encoder \tsd{} is the retraining under the current protocol, not \tsdv{}. In \SameCfgPairs{} encoder pairs that retraining uses uniform rank and equals Uniform-QV in configuration. Bold marks the best mean in a row, and the per-task scores are in Appendix~\ref{app:ctrl}.}
\label{tab:ctrl}
\centering
\footnotesize
\begin{tabular*}{\textwidth}{@{\extracolsep{\fill}}lrrrr@{}}
\toprule
Backbone & \tsd{} & Uniform-QV & LoRA-r4 & GoRA \\
\midrule
\TabCtrl
\bottomrule
\end{tabular*}
\end{table}

\begin{table}[!htbp]
\caption{The difference between LoRA and \tsd{} on the \DecPairs{} decoder pairs, split into three steps. Ahead counts the pairs in which the first arm has the higher five-seed mean, and Mean is the mean difference in points. The interval is a 95\% percentile bootstrap interval over pairs, and Share is the percentage of the total. The last two columns give the raw and the Holm-adjusted $p$ of the exact signed-rank test. The first two steps keep the adapter parameter count and the training settings of \tsd{}, and in the second the update scale doubles. The third step doubles the parameters, switches to the baseline settings and adds the choice between two baseline configurations.}
\label{tab:steps}
\centering
\footnotesize
\begin{tabular*}{\textwidth}{@{\extracolsep{\fill}}lrrcrrr@{}}
\toprule
Step & Ahead & Mean & 95\% interval & Share & $p$ & Holm $p$ \\
\midrule
\TabSteps
\bottomrule
\end{tabular*}
\end{table}

\textbf{Decomposition of the Difference:}\label{sec:controls} Table~\ref{tab:steps} splits the difference between LoRA and \tsd{} on the decoders into three steps. Uniform-QV is \StepAllocGap{} points above \tsd{}, which is \StepAllocShare{} percent of the total. LoRA-r4 is a further \StepMatGap{} points above Uniform-QV, or \StepMatShare{} percent. The LoRA baseline is \StepParamGap{} points above LoRA-r4, or \StepParamShare{} percent. Only the first two steps keep the parameter count and the training settings of \tsd{}. The third doubles the adapter parameters, switches to the baseline settings and adds the choice between two configurations. It is the largest step and the only one that is significant after correction. No control separates its parts.

\begin{table}[!htbp]
\caption{The allocation contrast, Uniform-QV minus \tsd{}, in points. A pair is one task on one backbone. Wins counts the pairs in which Uniform-QV has the higher five-seed mean. The interval is a 95\% percentile bootstrap interval over pairs, and $p$ comes from the exact signed-rank test where at least six pairs differ. Only the first row belongs to the confirmatory family, and the other rows are exploratory. The last row holds the \SameCfgPairs{} encoder pairs in which both arms are one configuration. Of these, \SameCfgIdentical{} tie, and the other differences are variation between runs.}
\label{tab:alloc}
\centering
\footnotesize
\begin{tabular*}{\textwidth}{@{\extracolsep{\fill}}lrrrrrcr@{}}
\toprule
Subset & Pairs & Wins & Losses & Mean & Median & 95\% interval & $p$ \\
\midrule
\TabAlloc
\bottomrule
\end{tabular*}
\end{table}

\textbf{Allocation Against Uniform Rank:} The searched allocation does not improve on uniform rank (Table~\ref{tab:alloc}). On the decoders Uniform-QV is more accurate in \StepAllocWins{} of \DecPairs{} pairs and less accurate in \StepAllocLosses{}. The mean difference is \StepAllocGap{} points in favor of uniform rank, with a pair-level 95\% interval of \StepAllocCiLo{} to \StepAllocCiHi{}. That is $p \FamStepAllocP$ in the test and $p \HolmStepAllocP$ after Holm's correction, so the loss is not significant in the family. A test over the eight task means, each averaged over the three decoders, gives $p \AllocTaskP$. The backbone means are \AllocBbQwen{} points on Qwen2.5-1.5B, \AllocBbLlama{} on Llama-3.2-1B and \AllocBbGemma{} on Gemma-3-1B. The mean stays between \AllocLotoLo{} and \AllocLotoHi{} points when any one task is left out.

A secondary analysis covers the encoder pairs. On the \AllocEncPairs{} pairs with a current search Uniform-QV is ahead in \AllocEncWins{}, by \AllocEncGap{} points on average. One pair, RoBERTa-base on RTE with \RteHoldoutN{} holdout examples, differs by \AllocBigGap{} points. It supplies \AllocEncBigShare{} percent of the summed encoder difference. Decoders and these encoders together give \AllocGap{} points over \AllocPairs{} pairs, and \AllocNoBigGap{} without that pair. These subset results are exploratory. They agree with the decoders in sign and add no evidence of a gain.

The \SameCfgPairs{} same-configuration pairs give a scale for these numbers. Their two runs are identical in \SameCfgIdentical{} pairs and differ in \SameCfgDiffer{}, by a median of \SameCfgMedianDiff{} points and at most \SameCfgMaxDiff{}. A difference of a few tenths of a point in one cell is therefore within the variation between runs.

\textbf{Matrices and GoRA:} At the same parameter count, spreading the rank over all four projections is more accurate. On the decoders LoRA-r4 is \StepMatGap{} points above Uniform-QV ($p \FamStepMatP$, corrected $p \HolmStepMatP$). Over all \CtrlPairsAll{} pairs it is ahead in \MatWinsAll{}, by \MatGapAll{} points on average. The margin is \MatGapCurrent{} points on the \AllocPairs{} pairs with current settings and \MatGapReused{} on the \SameCfgPairs{} pairs with reused ones. The contrast has a rival reading. LoRA-r4 runs at twice the update scale of Uniform-QV. Its margin may therefore come from the scale as well as from the wider set of matrices.

GoRA has the highest or tied highest mean on \CtrlGoraBestBackbones{} of 6 backbones (Table~\ref{tab:ctrl}). On the decoders it is \GoraTsdGap{} points above \tsd{} with about twice the adapter parameters ($p \FamGoraTsdP$). The LoRA baseline has about the parameter count of GoRA. Against it GoRA is more accurate in \GoraLoraWins{} of \DecPairs{} decoder pairs and less accurate in \GoraLoraLosses{}. The mean difference is \GoraLoraGap{} points, with an interval of \GoraLoraCiLo{} to \GoraLoraCiHi{} ($p \FamGoraLoraP$). GoRA as run here therefore shows no gain over LoRA. The comparison does not isolate its allocation. GoRA also changes the initialization and the scale, and it had no search while each LoRA cell is the better of two configurations.

Together the results describe a trade-off rather than an improvement. The parameter saving of \tsd{} comes from the choice of matrices. At equal parameter count the searched allocation gives no gain. The decoder data lean toward a small loss, which is not significant after correction. Section~\ref{sec:discussion} discusses what the saving does and does not measure.

\section{Analysis}\label{sec:analysis}

\begin{table}[!htbp]
\caption{Single-signal allocation at seed \AblSeed{}, with the current probe and multiplied by 100. Each arm reuses the searched configuration of its task and sets one weight to one. Ent., Grad. and Roll. denote entropy, gradient and rollout. Mix is the searched weight mix at the same seed, available for the decoders only. Metrics follow Table~\ref{tab:data}, and scores are on the holdout half of each development set. Bold marks the best arm in a row, and ties are all bold. Each entry is a single run, so small differences are within seed variation.}
\label{tab:ablation}
\centering
\footnotesize
\begin{tabular*}{\textwidth}{@{}c@{\extracolsep{\fill}}c@{}}
\begin{minipage}[t]{0.42\textwidth}
\centering
\begin{tabular*}{\linewidth}{@{\extracolsep{\fill}}lrrr@{}}
\toprule
Task & Ent. & Grad. & Roll. \\
\midrule
\TabAblEnc
\bottomrule
\end{tabular*}
\par\smallskip (a) Encoders.
\end{minipage} &
\begin{minipage}[t]{0.53\textwidth}
\centering
\begin{tabular*}{\linewidth}{@{\extracolsep{\fill}}lrrrr@{}}
\toprule
Task & Ent. & Grad. & Roll. & Mix \\
\midrule
\TabAblDec
\bottomrule
\end{tabular*}
\par\smallskip (b) Decoders.
\end{minipage}
\end{tabular*}
\end{table}

\textbf{Single Signal Ablation:} No signal is best across tasks (Table~\ref{tab:ablation}). Rollout alone is best in \AblDecBestRollout{} of 24 decoder rows, and gradient alone in \AblEncBestGradient{} of 24 encoder rows. The largest spread between arms is \AblEncSpreadMax{} points on RoBERTa RTE, where entropy alone collapses to near chance. On the decoders the searched mix reaches the best single signal in \AblDecFullBest{} of 24 rows. Its mean difference from the best arm is \AblDecFullMinusBest{} points, and from the mean arm \AblDecFullMinusMean{} points.

These differences are small against the variation between runs. Each entry is one run, and two runs of one configuration differ by up to \SameCfgMaxDiff{} points in the control data (Table~\ref{tab:alloc}). Four arms that were equal in expectation would produce a pattern of this kind. The ablation therefore cannot rank the signals, and it does not show that any fixed signal would beat the mix. It gives no sign that the searched weights find a better signal for each task.

\textbf{Layer Oracle:}\label{sec:oracle}
A direct test of a signal is whether it predicts the benefit of extra rank. On RoBERTa the oracle trains a uniform rank-\OracleBase{} adapter on the query and value projections. It then raises one layer at a time to rank \OracleBoost{}. The benefit of a layer is the change in the selection-half score, averaged over \OracleSeeds{} seeds on \OracleTasks{}. Because the scaling constant is fixed, the raised layer also runs at one third of the update scale. The mean Spearman correlation between signal and benefit across the 12 layers is \OracleRhoRollout{} for rollout, \OracleRhoEntropy{} for entropy and \OracleRhoGradient{} for gradient. None is significant, and the smallest $p$ of one task and signal is \OracleMinP{}. Over 12 layers only a correlation of about \OracleRhoCrit{} would be.

The benefit itself is not measured reliably. Its seed standard deviation averages \OracleBenefitSd{} points per layer, against a mean absolute benefit of \OracleBenefitAbs{} points. The benefit vectors of two seeds do not agree. Their mean Spearman correlation is \OracleSeedRhoRte{} on RTE and \OracleSeedRhoMrpc{} on MRPC, and the two tasks correlate at \OracleTaskRho{}. The benefit also correlates with the layer index at \OracleDepthRho{}, about as strongly as with either depth-dependent signal. The oracle at this size therefore measures noise and cannot test the signals.

\begin{table}[!htbp]
\caption{Agreement between the probe signals. Each value is the Spearman correlation across layers between two signals of the current probe, averaged over the eight tasks of the backbone. $E$, $G$ and $R$ denote entropy, gradient and rollout.}
\label{tab:agree}
\centering
\footnotesize
\begin{tabular*}{\textwidth}{@{\extracolsep{\fill}}lrrr@{}}
\toprule
Backbone & $\rho(E,G)$ & $\rho(E,R)$ & $\rho(G,R)$ \\
\midrule
\TabAgree
\bottomrule
\end{tabular*}
\end{table}

\textbf{Signal Agreement:} The three signals rank the layers differently (Table~\ref{tab:agree}). Across the layers of one probe, gradient and rollout are negatively correlated on five of the six backbones. Their mean Spearman correlation is \AgreeGR{}. Entropy is close to uncorrelated with both (\AgreeEG{} and \AgreeER{}). The disagreement follows depth. Rollout decreases with depth in almost every probe, with a mean correlation of \DepthRollout{} with the layer index. That decrease is largely built into the rollout increment (Section~\ref{sec:signals}). Gradient increases with depth (\DepthGradient{}), and entropy has no trend (\DepthEntropy{}). A mixture of the gradient and rollout terms therefore trades a late-layer profile against an early-layer one. The searched weights decide which of the two profiles dominates.

\begin{figure}[!htbp]
\centering
\includegraphics{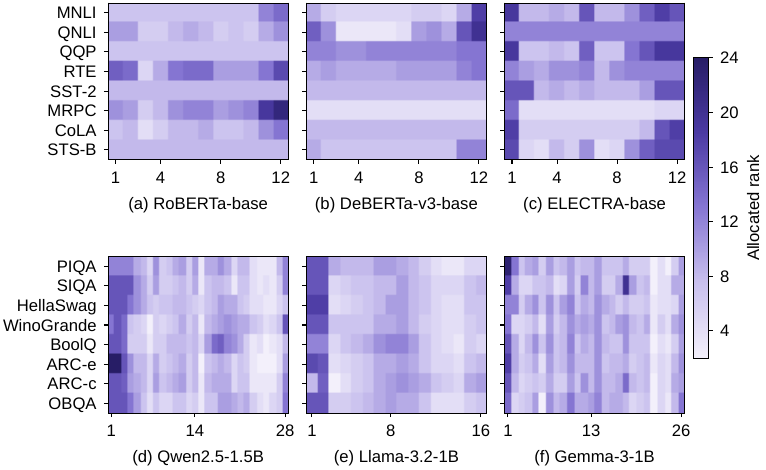}
\caption{Selected rank allocations of every task, with one row per task and one column per layer. Panels (a) to (c) show the encoder allocations of \tsdv{}, whose search also chose the budget. Panels (d) to (f) show the decoders with the current probe at a budget of \BaseRank{} ranks per layer. Darker cells receive more rank, on one color scale for all panels.}
\label{fig:alloc}
\end{figure}

\textbf{Allocation Patterns:} Figure~\ref{fig:alloc} shows every selected allocation. In \tsdv{}, \EncUniformAlloc{} of the 24 encoder allocations are exactly uniform. The searched budget of each equaled $L$ times the lower or upper rank bound. There \tsdv{} reduces to uniform LoRA with searched hyperparameters, and the corresponding single-signal arms tie. Across all 24 encoder allocations the last two layers receive \EncShareLast{} percent of the budget, against \EncShareUniform{} percent under uniform rank.

With the current probe no decoder allocation is uniform, and ranks span \DecRankMin{} to \DecRankMax{}. The first two layers receive \DecShareFirst{} percent of the budget on average, against \DecShareUniform{} percent under uniform rank. This share follows the early-layer profile of the rollout term. The allocations are also alike across tasks. Two tasks of the same decoder have a mean Spearman correlation of \DecTaskRho{} between their rank vectors. The probe therefore mostly describes the backbone rather than the task.

\begin{figure}[!htbp]
\centering
\includegraphics[width=\linewidth]{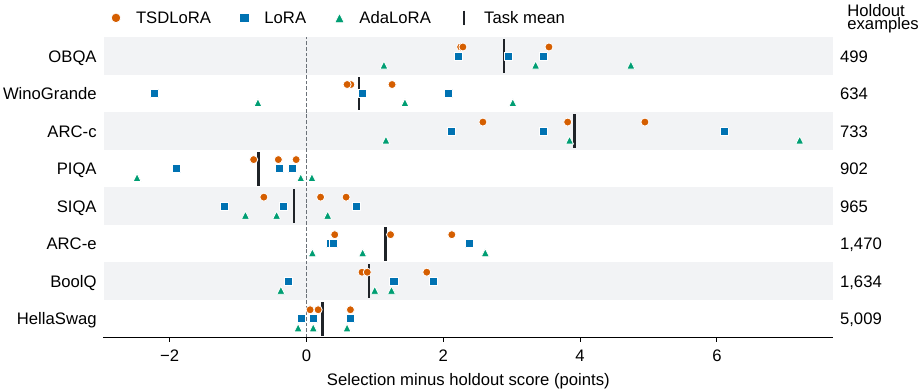}
\caption{Selection optimism of the decoder retraining runs, with one row per task in order of holdout size. Each point is one backbone for one method. It shows the mean over five seeds of the selection-half score minus the holdout score at the epoch chosen on the selection half. The vertical bar is the mean of the nine points of a task, and the dashed line marks zero. The column on the right gives the number of holdout examples.}
\label{fig:gap}
\end{figure}

\textbf{Selection Optimism:} The holdout half measures how much selection overstates a result. The selected trial of each of the \SearchGapN{} decoder searches scores higher on the selection half than on the holdout half. On average the excess is \SearchGapMean{} points, and it reaches \SearchGapMax{} points. Early stopping adds a smaller bias of the same kind (Fig.~\ref{fig:gap}).

At the chosen epoch of the retraining runs the selection score is higher by \GapTsd{} points for \tsd{}, \GapLora{} for LoRA and \GapAda{} for AdaLoRA. The gap tends to shrink as the holdout half grows, with a Spearman correlation of \GapRho{} over \GapN{} cells. Each cell is one task, backbone and method. The cells share eight holdout sizes and the trend is not monotone, so the correlation is descriptive. Tasks with fewer than 1,000 holdout examples average \GapSmall{} points against \GapLarge{} for larger ones. \tsdv{} reports the selection score. A protocol of that kind inherits a bias of this size, which is comparable to the differences between methods.

\section{Discussion}\label{sec:discussion}

\textbf{What the Controls Establish:} At equal parameter count the searched allocation gives no gain over uniform rank on the same matrices (Table~\ref{tab:alloc}). The decoder data lean toward a loss of \StepAllocGap{} points, which is not significant after correction and is absent on one of three backbones. The statement holds for the searched mixture only, since no single-signal arm was compared with uniform rank over five seeds. It also holds for these pairs only. With three backbones per family the study cannot bound the effect on a new backbone.

\textbf{Candidate Explanations:} The experiments do not identify why the allocation fails to help, and four explanations remain open. The first is that the composite score does not track the benefit of extra rank. That reading fits the signal analysis. The rollout increment falls with depth by construction, and the gradient norm rises with depth (Table~\ref{tab:agree}). Their mixture is therefore close to a choice between two depth profiles. Allocations also differ more between backbones than between tasks (Fig.~\ref{fig:alloc}). The oracle is too noisy to test the reading. The second explanation is the update scale. A layer that receives more rank also receives a smaller factor $\alpha / r_\ell$, and that factor is reported to slow learning at higher rank~\cite{kalajdzievski2023rslora}. This coupling therefore works against the layers that the allocation favors. The third is the search, which picks the weights on a selection half whose own optimism often exceeds one point (Fig.~\ref{fig:gap}). The fourth is that rank is not a binding constraint at this budget. Rank 4 on four projections is at least as accurate as rank 8 on two, and uniform rank was not run at other budgets. If added rank buys little anywhere, no importance signal can help.

Five controls would separate these explanations. Three change the allocation. They hold the scale fixed, assign the same ranks to permuted layers or allocate from depth alone. The other two are uniform rank at several budgets and an oracle large enough to be reliable. A probe of a randomly initialized backbone would show how much of the rollout increment is built in~\cite{adebayo2018sanity}.

\textbf{What the Parameter Saving Measures:} Halving the parameter count on the decoders comes from adapting the query and value projections, not from the allocation. Table~\ref{tab:steps} shows what the saving costs. Of the difference from LoRA, \StepAllocShare{} percent lies in the allocation step and \StepMatShare{} percent in the matrices step at equal parameter count. The remaining \StepParamShare{} percent coincides with the doubled parameter count and the baseline settings. In the experiments of \citet{hu2022lora}, the query and value projections together performed best under a fixed budget, level with all four at half the rank. Those authors concluded that adapting more matrices is preferable to a larger rank on fewer. QLoRA likewise found the number of adapted layers more important than the rank~\cite{dettmers2023qlora}. The matrices step is consistent with both.

\textbf{Implications:} These results concern one design. It is a searched mixture of three signals on two projections, with a scale tied to the rank. It was tested at one rank budget and on models of at most 1.5B parameters. The results do not show that allocation before training cannot help. Two practices would have exposed the outcome earlier. A proposed allocation should be compared with uniform rank at equal parameter count and equal search budget. Scores should come from a split that neither the search nor early stopping has seen. In our data that choice alone moves scores by more than the differences between methods (Fig.~\ref{fig:gap}). A third practice concerns the signals. A statistic should be checked against a randomized model and against depth alone before it is read as importance.

\subsection{Limitations}\label{sec:limitations}

The decoder comparison with LoRA does not isolate allocation, because \tsd{} adapts two projections and the baselines four. The controls isolate the rank vector, but that vector also sets the update scale of each layer. No arm separates the two, and no arm separates the composite score from the allocator. The matrices step changes the update scale as well as the set of matrices. In the third step of Table~\ref{tab:steps} the parameter count changes together with the training settings. The baselines have no search of their own, while \tsd{} had \TrialsV{} trials per pair. GoRA~\cite{he2025gora} is a reimplementation that runs with the default LoRA settings. Its scores show what it reaches in this setup rather than GoRA at its best.

The encoder evidence is secondary. A searched allocation under the current probe is available for \AllocEncPairs{} of the 24 encoder pairs. Which pairs they are follows from which search records exist. One of them supplies \AllocEncBigShare{} percent of their summed difference. For the other \SameCfgPairs{} pairs the reused settings were selected on the full development set, which contains the holdout half. The results of \tsdv{} in Appendix~\ref{app:vone} differ from the current protocol in probe, search space and selection split. Their run records were lost, and the scores are taken from an earlier report of this study. They are reported as a record and are not comparable with the decoder results.

The tests treat pairs of task and backbone as units. The intervals resample pairs without modeling the dependence between them, which is why the task-level test and the backbone means are reported. In \FloorCells{} decoder pairs no arm exceeds chance by \FloorMargin{} points, so those pairs carry little information. Without them the allocation step is \StepAllocGapNoFloor{} points. Table~\ref{tab:ctrl-full} reports means without seed dispersion. The ablation has one run per arm, and the oracle does not measure its benefit reliably. All backbones have at most 1.5B parameters, and one rank budget was tested. Decoder tasks are cast as multiple-choice classification, so the results do not cover generative fine-tuning. Training time is not compared, because runs were spread over GPUs of different types.

\subsection{Ethical Considerations}\label{sec:ethics}

The work fine-tunes public models on public benchmarks and releases no new data. Its main cost is compute. The searches and the five-seed retraining of three methods and three controls on 48 task and backbone pairs ran on consumer GPUs. A negative result of this kind may save that cost for others considering the same design.

\section{Conclusion}\label{sec:conclusion}

We tested one way of allocating LoRA rank before training, a searched mixture of three layer signals on the query and value projections. On three decoders the method trains half the adapter parameters of LoRA and is \StepTotalGap{} points less accurate on average. Control arms split that difference into three steps. The searched allocation is \StepAllocGap{} points below uniform rank on the same projections, which is not significant after correction. Rank 4 on four projections adds \StepMatGap{} points at the same parameter count and twice the update scale. The LoRA baseline adds \StepParamGap{} points with twice the parameters and its own settings. The allocation therefore gives no gain over uniform rank in this study, on the decoders or on the encoder pairs that test it. Its rollout signal falls with depth by construction, its gradient signal rises with depth, and its allocations reflect the backbone more than the task. The experiments do not identify why the allocation fails to help. A control with the scale held fixed, a permuted allocation and uniform rank at several budgets are the next steps.

\section*{Data and Code Availability}

All datasets are public benchmarks, namely GLUE and the eight commonsense reasoning tasks listed in Section~\ref{sec:setup}. The code, the fixed data splits and the per-seed results of the current protocol are available from the authors on request.

\begin{appendices}

\section{Protocol Details}\label{app:protocol}

\textbf{Method Versions:} Table~\ref{tab:versions} lists the four configurations that appear under the name \tsd{}.

\begin{table}[!htbp]
\caption{Configurations reported under the name \tsd{}. \tsdv{} appears in Tables~\ref{tab:params}, \ref{tab:sd-enc} and~\ref{tab:main-enc} and in panels (a) to (c) of Fig.~\ref{fig:alloc}. The decoder configuration appears in every other decoder result. The two encoder configurations of the current protocol appear in Tables~\ref{tab:ctrl}, \ref{tab:alloc} and~\ref{tab:ctrl-full}, and the searched one also in Table~\ref{tab:ablation}.}
\label{tab:versions}
\centering
\footnotesize
\begin{tabular*}{\textwidth}{@{\extracolsep{\fill}}>{\raggedright\arraybackslash}p{0.20\textwidth}>{\raggedright\arraybackslash}p{0.10\textwidth}>{\raggedright\arraybackslash}p{0.24\textwidth}>{\raggedright\arraybackslash}p{0.16\textwidth}>{\raggedright\arraybackslash}p{0.15\textwidth}@{}}
\toprule
Configuration & Probe & Search & Budget and matrices & Selection \\
\midrule
\tsdv{}, encoders & First & Budget, bounds, matrices, weights and training settings & Searched & Full development set \\
\tsd{}, decoders & Current & Weights, rank ceiling and training settings & $\BaseRank L$ on query and value & Selection half \\
\tsd{}, encoders with a current search & Current & Weights, rank ceiling and training settings & $\BaseRank L$ on query and value & Selection half \\
\tsd{}, other encoders & None, uniform rank & Training settings of \tsdv{} & $\BaseRank L$ on query and value & Full development set \\
\bottomrule
\end{tabular*}
\end{table}

\textbf{Current Search Space:} Learning rate in $[5 \times 10^{-5}, 4 \times 10^{-4}]$ on a log scale for decoders and $[2 \times 10^{-5}, 10^{-3}]$ for encoders. Batch size in $\{4, 8\}$ for decoders and $\{16, 32\}$ for encoders. Epochs in $[2, 8]$ for decoders. Weight decay in $\{0, 0.01, 0.1\}$, $\alpha \in \{16, 32\}$, dropout in $[0, 0.2]$, $r_{\max} \in \{12, 16, 24\}$, and each signal weight in $[0.05, 1]$ before normalization. The budget is $\BaseRank L$ and $r_{\min} = \RankMin$. Decoder trials use seed 42.

\textbf{First Search Space:} The results of \tsdv{} come from roughly \TrialsVone{} trials per pair. That search covered the budget in $[48, 144]$ in steps of 12, $r_{\min} \in [2, 8]$ and $r_{\max} \in [12, 24]$. It also searched the adapted matrices among the four attention projections and the training settings.

\textbf{Baseline Settings:} The default LoRA configuration uses rank 8, $\alpha = 16$, dropout 0.1 and weight decay 0.1. Its warm-up covers 6 percent of the steps, and its learning rate is $1.95 \times 10^{-4}$. That rate is half the best value of one 60-trial LoRA search on Llama-3.2-1B and HellaSwag. The effective batch size is 32. Training runs for at most 10 epochs, or 15 on ARC-e and ARC-c, with early stopping. AdaLoRA uses $\alpha = 32$ and a learning rate of $5 \times 10^{-4}$. Its rank stays at 12 for the first 10 percent of the steps, falls toward 8 and is fixed for the last 30 percent. Its orthogonality weight is 0.1. The shared configuration of a baseline takes eight settings from the \tsd{} search of the task. They are the learning rate, batch size, epochs, warm-up, weight decay, gradient accumulation, $\alpha$ and dropout.

\textbf{GoRA Settings:} GoRA accumulates the gradient of the frozen weights over 32 batches and scores each module by the mean of $\lvert W \odot G \rvert$. It allocates ranks between 4 and 32 at the parameter count of rank-8 LoRA. It initializes $B$ from the same gradient with a step size of 0.05. Its training settings are those of the default LoRA configuration.

\textbf{Oracle Settings:} The oracle uses $\alpha = 16$, dropout 0.1, weight decay 0.01, batch size 32 and seeds 42 to 44. It trains MRPC for 8 epochs at a learning rate of $3 \times 10^{-4}$ and RTE for 20 epochs at $10^{-4}$. Its correlations use the signals of the current probe.

\section{Standard Deviations}\label{app:sd}

Table~\ref{tab:sd-enc} adds the seed standard deviations to the \tsdv{} scores of Table~\ref{tab:main-enc}. Table~\ref{tab:sd-dec} does the same for the decoder scores of Table~\ref{tab:main}.

\begin{table}[!htbp]
\caption{Mean and sample standard deviation over five seeds for the encoder scores of \tsdv{} in Table~\ref{tab:main-enc}, multiplied by 100. Scope and metrics follow that table.}
\label{tab:sd-enc}
\footnotesize
\begin{tabular*}{\textwidth}{@{\extracolsep{\fill}}lrrr@{}}
\toprule
Task & LoRA & AdaLoRA & \tsd{} \\
\midrule
\TabSdEnc
\bottomrule
\end{tabular*}
\end{table}

\begin{table}[!htbp]
\caption{Mean and sample standard deviation over five seeds for the decoder scores in Table~\ref{tab:main}, multiplied by 100. Scope, metrics and baseline selection follow that table.}
\label{tab:sd-dec}
\footnotesize
\begin{tabular*}{\textwidth}{@{\extracolsep{\fill}}lrrr@{}}
\toprule
Task & LoRA & AdaLoRA & \tsd{} \\
\midrule
\TabSdDec
\bottomrule
\end{tabular*}
\end{table}

\section{Control Scores}\label{app:ctrl}

Table~\ref{tab:ctrl-full} lists the control scores of Table~\ref{tab:ctrl} for every task.

\begin{table}[!htbp]
\caption{Per-task scores of the controls in Table~\ref{tab:ctrl}, as the mean over five seeds on the holdout half of each development set, multiplied by 100. Metrics follow Table~\ref{tab:data}. Bold marks the best mean in a row. An asterisk marks the \SameCfgPairs{} pairs in which the \tsd{} retraining uses uniform rank, so that \tsd{} and Uniform-QV are one configuration. The letter c marks the decoder pairs in which no arm exceeds chance by \FloorMargin{} points.}
\label{tab:ctrl-full}
\footnotesize
\begin{tabular*}{\textwidth}{@{\extracolsep{\fill}}lrrrr@{}}
\toprule
Task & \tsd{} & Uniform-QV & LoRA-r4 & GoRA \\
\midrule
\TabCtrlFull
\bottomrule
\end{tabular*}
\end{table}

\section{First Version Results}\label{app:vone}

The scores of \tsdv{} are taken from an earlier report of this study. The run records of that version were lost and could not be restored, so no per-seed scores exist for it.

\tsdv{} trails LoRA in \EncLossLora{} of \EncPairs{} encoder pairs, by a mean difference of \EncGapLora{} points (Table~\ref{tab:main-enc}, $W = \EncWLora$, $p \EncPLora$). Its mean difference from AdaLoRA is \EncGapAda{} points, but that value rests on the diverged DeBERTa-v3 RTE cell. Without it the mean is \EncGapAdaNoDiv{}. The median over all pairs is \EncMedianAda{} in favor of AdaLoRA ($W = \EncWAda$, $p \EncPAda$). The seed standard deviations average \EncSdTsd{} points for \tsdv{}, \EncSdLora{} for LoRA and \EncSdAda{} for AdaLoRA, and the AdaLoRA value includes the diverged seeds. These tests are exploratory. \tsdv{} differs from the current method in probe, search space and selection split, and its baselines use fixed defaults.

\begin{table}[!htbp]
\caption{Encoder scores of \tsdv{}, LoRA and AdaLoRA on the GLUE development sets, as the mean over five seeds and multiplied by 100. The scores come from the first probe version and from selection on the full development set. CoLA reports the Matthews correlation, STS-B the Pearson correlation and every other task accuracy. The dagger marks an AdaLoRA mean that includes three diverged seeds. Bold marks the best mean in a row, and each Mean row averages the eight tasks above it.}
\label{tab:main-enc}
\centering
\footnotesize
\begin{tabular*}{\textwidth}{@{\extracolsep{\fill}}lrrr@{}}
\toprule
Task & LoRA & AdaLoRA & \tsdv{} \\
\midrule
\TabMainEnc
\bottomrule
\end{tabular*}
\end{table}

\section{Confirmatory Tests}\label{app:family}

Table~\ref{tab:family} lists the \FamTests{} tests of the confirmatory family.

\begin{table}[!htbp]
\caption{The tests of the confirmatory family, all on the decoder pairs. Each row gives the number of pairs and the number $n$ of nonzero differences. Mean is the mean difference in points, with a 95\% percentile bootstrap interval over pairs. $W$ is the signed-rank statistic, $p$ its exact two-sided value and Holm $p$ the value after correction over the family. The values are computed from the five-seed means printed in Tables~\ref{tab:main} and~\ref{tab:ctrl-full}.}
\label{tab:family}
\centering
\footnotesize
\begin{tabular*}{\textwidth}{@{\extracolsep{\fill}}lrrrcrrr@{}}
\toprule
Contrast & Pairs & $n$ & Mean & 95\% interval & $W$ & $p$ & Holm $p$ \\
\midrule
\TabFamily
\bottomrule
\end{tabular*}
\end{table}

\end{appendices}


\begin{thebibliography}{51}
\providecommand{\natexlab}[1]{#1}
\providecommand{\url}[1]{\texttt{#1}}
\expandafter\ifx\csname urlstyle\endcsname\relax
  \providecommand{\doi}[1]{doi: #1}\else
  \providecommand{\doi}{doi: \begingroup \urlstyle{rm}\Url}\fi

\bibitem[Abnar and Zuidema(2020)]{abnar2020rollout}
Samira Abnar and Willem Zuidema.
\newblock Quantifying attention flow in transformers.
\newblock In \emph{Proceedings of the 58th Annual Meeting of the Association for Computational Linguistics}, pages 4190--4197. Association for Computational Linguistics, 2020.
\newblock \doi{10.18653/v1/2020.acl-main.385}.
\newblock URL \url{https://aclanthology.org/2020.acl-main.385}.

\bibitem[Adebayo et~al.(2018)Adebayo, Gilmer, Muelly, Goodfellow, Hardt, and Kim]{adebayo2018sanity}
Julius Adebayo, Justin Gilmer, Michael Muelly, Ian Goodfellow, Moritz Hardt, and Been Kim.
\newblock Sanity checks for saliency maps, 2018.
\newblock arXiv:1810.03292.

\bibitem[Akiba et~al.(2019)Akiba, Sano, Yanase, Ohta, and Koyama]{akiba2019optuna}
Takuya Akiba, Shotaro Sano, Toshihiko Yanase, Takeru Ohta, and Masanori Koyama.
\newblock Optuna: A next-generation hyperparameter optimization framework.
\newblock In \emph{Proceedings of the 25th ACM SIGKDD International Conference on Knowledge Discovery \& Data Mining}, pages 2623--2631, 2019.
\newblock \doi{10.1145/3292500.3330701}.

\bibitem[Ancona et~al.(2018)Ancona, Ceolini, {\"O}ztireli, and Gross]{ancona2018gradient}
Marco Ancona, Enea Ceolini, Cengiz {\"O}ztireli, and Markus Gross.
\newblock Towards better understanding of gradient-based attribution methods for deep neural networks.
\newblock In \emph{International Conference on Learning Representations}, 2018.
\newblock URL \url{https://openreview.net/forum?id=Sy21R9JAW}.

\bibitem[Ben~Zaken et~al.(2022)Ben~Zaken, Goldberg, and Ravfogel]{benzaken2022bitfit}
Elad Ben~Zaken, Yoav Goldberg, and Shauli Ravfogel.
\newblock {B}it{F}it: Simple parameter-efficient fine-tuning for transformer-based masked language-models.
\newblock In \emph{Proceedings of the 60th Annual Meeting of the Association for Computational Linguistics (Volume 2: Short Papers)}, pages 1--9. Association for Computational Linguistics, 2022.
\newblock \doi{10.18653/v1/2022.acl-short.1}.
\newblock URL \url{https://aclanthology.org/2022.acl-short.1}.

\bibitem[Bergstra et~al.(2011)Bergstra, Bardenet, Bengio, and K{\'e}gl]{bergstra2011tpe}
James Bergstra, R{\'e}mi Bardenet, Yoshua Bengio, and Bal{\'a}zs K{\'e}gl.
\newblock Algorithms for hyper-parameter optimization.
\newblock In \emph{Advances in Neural Information Processing Systems}, volume~24, 2011.

\bibitem[Bisk et~al.(2020)Bisk, Zellers, Le~Bras, Gao, and Choi]{bisk2020piqa}
Yonatan Bisk, Rowan Zellers, Ronan Le~Bras, Jianfeng Gao, and Yejin Choi.
\newblock {PIQA}: Reasoning about physical commonsense in natural language.
\newblock In \emph{Proceedings of the AAAI Conference on Artificial Intelligence}, volume~34, pages 7432--7439, 2020.
\newblock \doi{10.1609/aaai.v34i05.6239}.

\bibitem[Chen et~al.(2023)Chen, Zhang, Shi, Li, Smola, and Yang]{chen2023designspaces}
Jiaao Chen, Aston Zhang, Xingjian Shi, Mu~Li, Alex Smola, and Diyi Yang.
\newblock Parameter-efficient fine-tuning design spaces, 2023.
\newblock arXiv:2301.01821.

\bibitem[Clark et~al.(2019)Clark, Lee, Chang, Kwiatkowski, Collins, and Toutanova]{clark2019boolq}
Christopher Clark, Kenton Lee, Ming-Wei Chang, Tom Kwiatkowski, Michael Collins, and Kristina Toutanova.
\newblock {B}ool{Q}: Exploring the surprising difficulty of natural yes/no questions.
\newblock In \emph{Proceedings of the 2019 Conference of the North American Chapter of the Association for Computational Linguistics: Human Language Technologies, Volume 1 (Long and Short Papers)}, pages 2924--2936. Association for Computational Linguistics, 2019.
\newblock \doi{10.18653/v1/N19-1300}.
\newblock URL \url{https://aclanthology.org/N19-1300}.

\bibitem[Clark et~al.(2020)Clark, Luong, Le, and Manning]{clark2020electra}
Kevin Clark, Minh-Thang Luong, Quoc~V. Le, and Christopher~D. Manning.
\newblock {ELECTRA}: Pre-training text encoders as discriminators rather than generators.
\newblock In \emph{International Conference on Learning Representations}, 2020.
\newblock URL \url{https://openreview.net/forum?id=r1xMH1BtvB}.

\bibitem[Clark et~al.(2018)Clark, Cowhey, Etzioni, Khot, Sabharwal, Schoenick, and Tafjord]{clark2018arc}
Peter Clark, Isaac Cowhey, Oren Etzioni, Tushar Khot, Ashish Sabharwal, Carissa Schoenick, and Oyvind Tafjord.
\newblock Think you have solved question answering? try {ARC}, the {AI2} reasoning challenge, 2018.
\newblock arXiv:1803.05457.

\bibitem[Dettmers et~al.(2023)Dettmers, Pagnoni, Holtzman, and Zettlemoyer]{dettmers2023qlora}
Tim Dettmers, Artidoro Pagnoni, Ari Holtzman, and Luke Zettlemoyer.
\newblock {QLoRA}: Efficient finetuning of quantized {LLMs}, 2023.
\newblock arXiv:2305.14314.

\bibitem[Ding et~al.(2023)Ding, Lv, Wang, Chen, Zhou, Liu, and Sun]{ding2023sora}
Ning Ding, Xingtai Lv, Qiaosen Wang, Yulin Chen, Bowen Zhou, Zhiyuan Liu, and Maosong Sun.
\newblock Sparse low-rank adaptation of pre-trained language models.
\newblock In \emph{Proceedings of the 2023 Conference on Empirical Methods in Natural Language Processing}, pages 4133--4145. Association for Computational Linguistics, 2023.
\newblock \doi{10.18653/v1/2023.emnlp-main.252}.
\newblock URL \url{https://aclanthology.org/2023.emnlp-main.252}.

\bibitem[Dror et~al.(2018)Dror, Baumer, Shlomov, and Reichart]{dror2018hitchhiker}
Rotem Dror, Gili Baumer, Segev Shlomov, and Roi Reichart.
\newblock The hitchhiker's guide to testing statistical significance in natural language processing.
\newblock In \emph{Proceedings of the 56th Annual Meeting of the Association for Computational Linguistics (Volume 1: Long Papers)}, pages 1383--1392. Association for Computational Linguistics, 2018.
\newblock \doi{10.18653/v1/P18-1128}.
\newblock URL \url{https://aclanthology.org/P18-1128}.

\bibitem[Frankle et~al.(2020)Frankle, Dziugaite, Roy, and Carbin]{frankle2021pruning}
Jonathan Frankle, Gintare~Karolina Dziugaite, Daniel~M. Roy, and Michael Carbin.
\newblock Pruning neural networks at initialization: Why are we missing the mark?, 2020.
\newblock arXiv:2009.08576.

\bibitem[{Gemma Team}(2025)]{gemma2025gemma3}
{Gemma Team}.
\newblock Gemma 3 technical report, 2025.
\newblock arXiv:2503.19786.

\bibitem[Grattafiori et~al.(2024)]{grattafiori2024llama3}
Aaron Grattafiori et~al.
\newblock The {L}lama 3 herd of models, 2024.
\newblock arXiv:2407.21783.

\bibitem[He et~al.(2025)He, Ye, Ren, Yuan, Zhou, Ju, and Chen]{he2025gora}
Haonan He, Peng Ye, Yuchen Ren, Yuan Yuan, Luyang Zhou, Shucun Ju, and Lei Chen.
\newblock {GoRA}: Gradient-driven adaptive low rank adaptation, 2025.
\newblock arXiv:2502.12171.

\bibitem[He et~al.(2023)He, Gao, and Chen]{he2023debertav3}
Pengcheng He, Jianfeng Gao, and Weizhu Chen.
\newblock {DeBERTaV3}: Improving {DeBERTa} using {ELECTRA}-style pre-training with gradient-disentangled embedding sharing.
\newblock In \emph{International Conference on Learning Representations}, 2023.
\newblock URL \url{https://openreview.net/forum?id=sE7-XhLxHA}.

\bibitem[Holm(1979)]{holm1979}
Sture Holm.
\newblock A simple sequentially rejective multiple test procedure.
\newblock \emph{Scandinavian Journal of Statistics}, 6\penalty0 (2):\penalty0 65--70, 1979.

\bibitem[Houlsby et~al.(2019)Houlsby, Giurgiu, Jastrzebski, Morrone, de~Laroussilhe, Gesmundo, Attariyan, and Gelly]{houlsby2019adapters}
Neil Houlsby, Andrei Giurgiu, Stanislaw Jastrzebski, Bruna Morrone, Quentin de~Laroussilhe, Andrea Gesmundo, Mona Attariyan, and Sylvain Gelly.
\newblock Parameter-efficient transfer learning for {NLP}.
\newblock In \emph{Proceedings of the 36th International Conference on Machine Learning}, pages 2790--2799, 2019.

\bibitem[Hu et~al.(2022)Hu, Shen, Wallis, Allen-Zhu, Li, Wang, Wang, and Chen]{hu2022lora}
Edward~J. Hu, Yelong Shen, Phillip Wallis, Zeyuan Allen-Zhu, Yuanzhi Li, Shean Wang, Lu~Wang, and Weizhu Chen.
\newblock {LoRA}: Low-rank adaptation of large language models.
\newblock In \emph{International Conference on Learning Representations}, 2022.
\newblock URL \url{https://openreview.net/forum?id=nZeVKeeFYf9}.

\bibitem[Hu et~al.(2023)Hu, Wang, Lan, Xu, Lim, Bing, Xu, Poria, and Lee]{hu2023llmadapters}
Zhiqiang Hu, Lei Wang, Yihuai Lan, Wanyu Xu, Ee-Peng Lim, Lidong Bing, Xing Xu, Soujanya Poria, and Roy Lee.
\newblock {LLM}-adapters: An adapter family for parameter-efficient fine-tuning of large language models.
\newblock In \emph{Proceedings of the 2023 Conference on Empirical Methods in Natural Language Processing}, pages 5254--5276. Association for Computational Linguistics, 2023.
\newblock \doi{10.18653/v1/2023.emnlp-main.319}.
\newblock URL \url{https://aclanthology.org/2023.emnlp-main.319}.

\bibitem[Jain and Wallace(2019)]{jain2019attention}
Sarthak Jain and Byron~C. Wallace.
\newblock Attention is not {E}xplanation.
\newblock In \emph{Proceedings of the 2019 Conference of the North American Chapter of the Association for Computational Linguistics: Human Language Technologies, Volume 1 (Long and Short Papers)}, pages 3543--3556. Association for Computational Linguistics, 2019.
\newblock \doi{10.18653/v1/N19-1357}.
\newblock URL \url{https://aclanthology.org/N19-1357}.

\bibitem[Kalajdzievski(2023)]{kalajdzievski2023rslora}
Damjan Kalajdzievski.
\newblock A rank stabilization scaling factor for fine-tuning with {LoRA}, 2023.
\newblock arXiv:2312.03732.

\bibitem[Lee et~al.(2023)Lee, Chen, Tajwar, Kumar, Yao, Liang, and Finn]{lee2023surgical}
Yoonho Lee, Annie~S. Chen, Fahim Tajwar, Ananya Kumar, Huaxiu Yao, Percy Liang, and Chelsea Finn.
\newblock Surgical fine-tuning improves adaptation to distribution shifts.
\newblock In \emph{International Conference on Learning Representations}, 2023.
\newblock URL \url{https://openreview.net/forum?id=APuPRxjHvZ}.

\bibitem[Lester et~al.(2021)Lester, Al-Rfou, and Constant]{lester2021prompt}
Brian Lester, Rami Al-Rfou, and Noah Constant.
\newblock The power of scale for parameter-efficient prompt tuning.
\newblock In \emph{Proceedings of the 2021 Conference on Empirical Methods in Natural Language Processing}, pages 3045--3059. Association for Computational Linguistics, 2021.
\newblock \doi{10.18653/v1/2021.emnlp-main.243}.
\newblock URL \url{https://aclanthology.org/2021.emnlp-main.243}.

\bibitem[Li and Liang(2021)]{li2021prefix}
Xiang~Lisa Li and Percy Liang.
\newblock Prefix-tuning: Optimizing continuous prompts for generation.
\newblock In \emph{Proceedings of the 59th Annual Meeting of the Association for Computational Linguistics and the 11th International Joint Conference on Natural Language Processing (Volume 1: Long Papers)}, pages 4582--4597. Association for Computational Linguistics, 2021.
\newblock \doi{10.18653/v1/2021.acl-long.353}.
\newblock URL \url{https://aclanthology.org/2021.acl-long.353}.

\bibitem[Liu et~al.(2024{\natexlab{a}})Liu, Wang, Yin, Molchanov, Wang, Cheng, and Chen]{liu2024dora}
Shih-Yang Liu, Chien-Yi Wang, Hongxu Yin, Pavlo Molchanov, Yu-Chiang~Frank Wang, Kwang-Ting Cheng, and Min-Hung Chen.
\newblock {DoRA}: Weight-decomposed low-rank adaptation.
\newblock In \emph{Proceedings of the 41st International Conference on Machine Learning}, pages 32100--32121, 2024{\natexlab{a}}.

\bibitem[Liu et~al.(2019)Liu, Ott, Goyal, Du, Joshi, Chen, Levy, Lewis, Zettlemoyer, and Stoyanov]{liu2019roberta}
Yinhan Liu, Myle Ott, Naman Goyal, Jingfei Du, Mandar Joshi, Danqi Chen, Omer Levy, Mike Lewis, Luke Zettlemoyer, and Veselin Stoyanov.
\newblock {RoBERTa}: A robustly optimized {BERT} pretraining approach, 2019.
\newblock arXiv:1907.11692.

\bibitem[Liu et~al.(2024{\natexlab{b}})Liu, Lyn, Zhu, Tian, and Graham]{liu2024alora}
Zequan Liu, Jiawen Lyn, Wei Zhu, Xing Tian, and Yvette Graham.
\newblock {AL}o{RA}: Allocating low-rank adaptation for fine-tuning large language models.
\newblock In \emph{Proceedings of the 2024 Conference of the North American Chapter of the Association for Computational Linguistics: Human Language Technologies (Volume 1: Long Papers)}, pages 622--641. Association for Computational Linguistics, 2024{\natexlab{b}}.
\newblock \doi{10.18653/v1/2024.naacl-long.35}.
\newblock URL \url{https://aclanthology.org/2024.naacl-long.35}.

\bibitem[Mangrulkar et~al.(2022)Mangrulkar, Gugger, Debut, Belkada, Paul, and Bossan]{mangrulkar2022peft}
Sourab Mangrulkar, Sylvain Gugger, Lysandre Debut, Younes Belkada, Sayak Paul, and Benjamin Bossan.
\newblock {PEFT}: State-of-the-art parameter-efficient fine-tuning methods.
\newblock \url{https://github.com/huggingface/peft}, 2022.

\bibitem[Merchant et~al.(2020)Merchant, Rahimtoroghi, Pavlick, and Tenney]{merchant2020bert}
Amil Merchant, Elahe Rahimtoroghi, Ellie Pavlick, and Ian Tenney.
\newblock What happens to {BERT} embeddings during fine-tuning?
\newblock In \emph{Proceedings of the Third BlackboxNLP Workshop on Analyzing and Interpreting Neural Networks for NLP}, pages 33--44. Association for Computational Linguistics, 2020.
\newblock \doi{10.18653/v1/2020.blackboxnlp-1.4}.
\newblock URL \url{https://aclanthology.org/2020.blackboxnlp-1.4}.

\bibitem[Michel et~al.(2019)Michel, Levy, and Neubig]{michel2019sixteen}
Paul Michel, Omer Levy, and Graham Neubig.
\newblock Are sixteen heads really better than one?
\newblock In \emph{Advances in Neural Information Processing Systems}, volume~32, 2019.

\bibitem[Mihaylov et~al.(2018)Mihaylov, Clark, Khot, and Sabharwal]{mihaylov2018obqa}
Todor Mihaylov, Peter Clark, Tushar Khot, and Ashish Sabharwal.
\newblock Can a suit of armor conduct electricity? a new dataset for open book question answering.
\newblock In \emph{Proceedings of the 2018 Conference on Empirical Methods in Natural Language Processing}, pages 2381--2391. Association for Computational Linguistics, 2018.
\newblock \doi{10.18653/v1/D18-1260}.
\newblock URL \url{https://aclanthology.org/D18-1260}.

\bibitem[Pan et~al.(2024)Pan, Liu, Diao, Pi, Zhang, Han, and Zhang]{pan2024lisa}
Rui Pan, Xiang Liu, Shizhe Diao, Renjie Pi, Jipeng Zhang, Chi Han, and Tong Zhang.
\newblock {LISA}: Layerwise importance sampling for memory-efficient large language model fine-tuning.
\newblock In \emph{Advances in Neural Information Processing Systems}, volume~37, 2024.

\bibitem[{Qwen Team}(2024)]{yang2024qwen25}
{Qwen Team}.
\newblock {Qwen2.5} technical report, 2024.
\newblock arXiv:2412.15115.

\bibitem[Rogers et~al.(2020)Rogers, Kovaleva, and Rumshisky]{rogers2020primer}
Anna Rogers, Olga Kovaleva, and Anna Rumshisky.
\newblock A primer in {BERT}ology: What we know about how {BERT} works.
\newblock \emph{Transactions of the Association for Computational Linguistics}, 8:\penalty0 842--866, 2020.
\newblock \doi{10.1162/tacl_a_00349}.
\newblock URL \url{https://aclanthology.org/2020.tacl-1.54}.

\bibitem[Sakaguchi et~al.(2020)Sakaguchi, Le~Bras, Bhagavatula, and Choi]{sakaguchi2020winogrande}
Keisuke Sakaguchi, Ronan Le~Bras, Chandra Bhagavatula, and Yejin Choi.
\newblock {W}ino{G}rande: An adversarial {W}inograd schema challenge at scale.
\newblock In \emph{Proceedings of the AAAI Conference on Artificial Intelligence}, volume~34, pages 8732--8740, 2020.
\newblock \doi{10.1609/aaai.v34i05.6399}.

\bibitem[Sap et~al.(2019)Sap, Rashkin, Chen, Le~Bras, and Choi]{sap2019siqa}
Maarten Sap, Hannah Rashkin, Derek Chen, Ronan Le~Bras, and Yejin Choi.
\newblock Social {IQ}a: Commonsense reasoning about social interactions.
\newblock In \emph{Proceedings of the 2019 Conference on Empirical Methods in Natural Language Processing and the 9th International Joint Conference on Natural Language Processing (EMNLP-IJCNLP)}, pages 4463--4473. Association for Computational Linguistics, 2019.
\newblock \doi{10.18653/v1/D19-1454}.
\newblock URL \url{https://aclanthology.org/D19-1454}.

\bibitem[Tenney et~al.(2019)Tenney, Das, and Pavlick]{tenney2019bert}
Ian Tenney, Dipanjan Das, and Ellie Pavlick.
\newblock {BERT} rediscovers the classical {NLP} pipeline.
\newblock In \emph{Proceedings of the 57th Annual Meeting of the Association for Computational Linguistics}, pages 4593--4601. Association for Computational Linguistics, 2019.
\newblock \doi{10.18653/v1/P19-1452}.
\newblock URL \url{https://aclanthology.org/P19-1452}.

\bibitem[Valipour et~al.(2023)Valipour, Rezagholizadeh, Kobyzev, and Ghodsi]{valipour2023dylora}
Mojtaba Valipour, Mehdi Rezagholizadeh, Ivan Kobyzev, and Ali Ghodsi.
\newblock {D}y{L}o{RA}: Parameter-efficient tuning of pre-trained models using dynamic search-free low-rank adaptation.
\newblock In \emph{Proceedings of the 17th Conference of the European Chapter of the Association for Computational Linguistics}, pages 3274--3287. Association for Computational Linguistics, 2023.
\newblock \doi{10.18653/v1/2023.eacl-main.239}.
\newblock URL \url{https://aclanthology.org/2023.eacl-main.239}.

\bibitem[Voita et~al.(2019)Voita, Talbot, Moiseev, Sennrich, and Titov]{voita2019heads}
Elena Voita, David Talbot, Fedor Moiseev, Rico Sennrich, and Ivan Titov.
\newblock Analyzing multi-head self-attention: Specialized heads do the heavy lifting, the rest can be pruned.
\newblock In \emph{Proceedings of the 57th Annual Meeting of the Association for Computational Linguistics}, pages 5797--5808. Association for Computational Linguistics, 2019.
\newblock \doi{10.18653/v1/P19-1580}.
\newblock URL \url{https://aclanthology.org/P19-1580}.

\bibitem[Wang et~al.(2019)Wang, Singh, Michael, Hill, Levy, and Bowman]{wang2019glue}
Alex Wang, Amanpreet Singh, Julian Michael, Felix Hill, Omer Levy, and Samuel~R. Bowman.
\newblock {GLUE}: A multi-task benchmark and analysis platform for natural language understanding.
\newblock In \emph{International Conference on Learning Representations}, 2019.
\newblock URL \url{https://openreview.net/forum?id=rJ4km2R5t7}.

\bibitem[Wiegreffe and Pinter(2019)]{wiegreffe2019attention}
Sarah Wiegreffe and Yuval Pinter.
\newblock Attention is not not explanation.
\newblock In \emph{Proceedings of the 2019 Conference on Empirical Methods in Natural Language Processing and the 9th International Joint Conference on Natural Language Processing (EMNLP-IJCNLP)}, pages 11--20. Association for Computational Linguistics, 2019.
\newblock \doi{10.18653/v1/D19-1002}.
\newblock URL \url{https://aclanthology.org/D19-1002}.

\bibitem[Wilcoxon(1945)]{wilcoxon1945}
Frank Wilcoxon.
\newblock Individual comparisons by ranking methods.
\newblock \emph{Biometrics Bulletin}, 1\penalty0 (6):\penalty0 80--83, 1945.
\newblock \doi{10.2307/3001968}.

\bibitem[Zellers et~al.(2019)Zellers, Holtzman, Bisk, Farhadi, and Choi]{zellers2019hellaswag}
Rowan Zellers, Ari Holtzman, Yonatan Bisk, Ali Farhadi, and Yejin Choi.
\newblock {H}ella{S}wag: Can a machine really finish your sentence?
\newblock In \emph{Proceedings of the 57th Annual Meeting of the Association for Computational Linguistics}, pages 4791--4800. Association for Computational Linguistics, 2019.
\newblock \doi{10.18653/v1/P19-1472}.
\newblock URL \url{https://aclanthology.org/P19-1472}.

\bibitem[Zhai et~al.(2023)Zhai, Likhomanenko, Littwin, Busbridge, Ramapuram, Zhang, Gu, and Susskind]{zhai2023entropy}
Shuangfei Zhai, Tatiana Likhomanenko, Etai Littwin, Dan Busbridge, Jason Ramapuram, Yizhe Zhang, Jiatao Gu, and Joshua~M. Susskind.
\newblock Stabilizing transformer training by preventing attention entropy collapse.
\newblock In \emph{Proceedings of the 40th International Conference on Machine Learning}, pages 40770--40803, 2023.

\bibitem[Zhang et~al.(2023{\natexlab{a}})Zhang, Li, Chen, Jiang, Wang, and Qian]{zhang2023increlora}
Feiyu Zhang, Liangzhi Li, Junhao Chen, Zhouqiang Jiang, Bowen Wang, and Yiming Qian.
\newblock {IncreLoRA}: Incremental parameter allocation method for parameter-efficient fine-tuning, 2023{\natexlab{a}}.
\newblock arXiv:2308.12043.

\bibitem[Zhang et~al.(2023{\natexlab{b}})Zhang, Chen, Bukharin, He, Cheng, Chen, and Zhao]{zhang2023adalora}
Qingru Zhang, Minshuo Chen, Alexander Bukharin, Pengcheng He, Yu~Cheng, Weizhu Chen, and Tuo Zhao.
\newblock Adaptive budget allocation for parameter-efficient fine-tuning.
\newblock In \emph{International Conference on Learning Representations}, 2023{\natexlab{b}}.
\newblock URL \url{https://openreview.net/forum?id=lq62uWRJjiY}.

\bibitem[Zhang et~al.(2024)Zhang, Qiang, Somayajula, and Xie]{zhang2024autolora}
Ruiyi Zhang, Rushi Qiang, Sai~Ashish Somayajula, and Pengtao Xie.
\newblock {AutoLoRA}: Automatically tuning matrix ranks in low-rank adaptation based on meta learning.
\newblock In \emph{Proceedings of the 2024 Conference of the North American Chapter of the Association for Computational Linguistics: Human Language Technologies (Volume 1: Long Papers)}. Association for Computational Linguistics, 2024.

\end{thebibliography}
\end{document}